%% file: main.tex
\documentclass{article}
\usepackage{iclr2027_conference,times}
\usepackage[T1]{fontenc}

\usepackage{amsmath}
\usepackage{amssymb}
\usepackage{amsthm}
\usepackage{tcolorbox}
\usepackage{booktabs}
\usepackage{graphicx}
\usepackage{subcaption}
\usepackage{wrapfig}
\usepackage{xcolor}
\usepackage{colortbl}
\usepackage{placeins}

\definecolor{blkA}{RGB}{226,236,247}
\definecolor{blkB}{RGB}{247,241,227}
\definecolor{blkC}{RGB}{229,243,231}
\definecolor{blkD}{RGB}{240,233,246}
\usepackage{hyperref}
\usepackage{url}

\newtheorem{proposition}{Proposition}
\newtheorem{theorem}{Theorem}

\newtheorem{assumption}{Assumption}
\theoremstyle{remark}
\newtheorem{remark}{Remark}

\newcommand{\maketitlesupplementary}{%
  \begin{center}\Large\bf Supplementary Material\end{center}\vspace{1em}}

\title{Image-Dependent Calibration Maps for \\ Compound Segmentation Losses}

\author{Laurin Lux$^{1,2,4}$, Jonas Weidner$^{2,4}$, Daniel Rueckert$^{2,3,4}$, Johannes C.~Paetzold$^{1,5}$ \&\\
\textbf{Alexander H.~Berger}$^{1,2}$ \\
$^{1}$Weill Cornell Medicine, New York, USA \\
$^{2}$Technical University of Munich, Munich, Germany \\
$^{3}$Department of Computing, Imperial College London, UK \\
$^{4}$Munich Center for Machine Learning (MCML), Munich, Germany \\
$^{5}$Cornell Tech, New York, USA \\
\texttt{laurin.lux@tum.de}
}

\iclrfinalcopy

\begin{document}
\maketitle

\input{sec/0_abstract}

\input{sec/1_intro}

\input{sec/2_related_work}

\input{sec/3_links_from_gradients}

\input{sec/4_f_D_estimation}

\input{sec/5_compound_segmentation_losses}

\input{sec/6_experiments}

\input{sec/7_conclusion_and_discussion}

\label{pg:endbody}

\newpage
\section*{Reproducibility statement}
The models use nnU-Net with its planner configuration and are trained using the public \texttt{nnUNetv2} pipeline without modification. The five tasks are public Medical Segmentation Decathlon Task03 (liver, tumor label only), Task07 (pancreas, organ and tumor merged into one foreground class), Task09 (spleen), Task10 (colon), and KiTS23 (tumor label only) (Sup.~\ref{sec:suppl:protocol}). Two schedules are used, $T = 1000$ and $T = 2000$ epochs. Unless stated otherwise, all reported numbers come from nnU-Net's fold 0. The cross-validation in Sup.~\ref{sec:suppl:crossval} uses all five folds, and the checkpoint analysis in Sup.~\ref{sec:suppl:epochs} uses fold 4. The evaluation region, the admission rules, and the leave-one-case-out protocol used are described in Sup.~\ref{sec:suppl:protocol}. The code is available at \url{https://github.com/luxtu/compound-loss-calibration}.

\section*{Ethics statement}
This work uses only publicly available, de-identified retrospective imaging datasets, under their respective licenses and intended research use.

\section*{AI use statement}
In this work, we used generative AI tools to generate the synthetic data sets with a known posterior (Sup.~\ref{sec:suppl:fsweep} and~\ref{sec:suppl:volfluct}), to formulate mathematical claims and provide ingredients for their proofs, to assist in writing the proofs (Sup.~\ref{sec:proofs}), to co-develop the research methodology and the experiments, in particular those with a known posterior, to implement the methods, and to help develop parts of the theoretical model. Results were discussed and interpreted iteratively with AI support, and this joint discussion and interpretation led to a joint refinement of hypotheses. We have not used generative AI tools for translation or for the cleaning or reformatting of data sets, and qualitative or thematic data analysis does not apply to this work. Additionally, we used generative AI tools to design and revise figures. We have reviewed all AI-assisted work. Mathematical claims and interpretations of results were checked by the authors before being included in the paper. The code was tested for correctness. We take responsibility for the final content of this work, including text, claims, or artifacts produced with the aid of generative AI.

\bibliography{bib}
\bibliographystyle{iclr2027_conference}

\appendix
\input{sec/X_suppl}

\end{document}

%% file: sec/0_abstract.tex
\begin{abstract}
In many domains, a segmentation network has to provide more than a binary decision: a calibrated probability map. For example, in radiotherapy planning, treatment margins and dose can be defined based on the probability that a specific area (i.e., voxel in the image) belongs to a tumor. 
However, models trained with compound losses, such as cross-entropy plus soft Dice, encode different posterior probabilities into the same output.
This shift is caused by the optimum forced by the compound loss. By balancing the opposing loss gradients at a stationary point, we derive a calibration map $\Psi_{f,D}$ in closed form, parameterized by two properties of the image, the foreground fraction $f$ and the attained Dice $D$. We describe this map for the example of the cross-entropy plus soft Dice compound loss, and show that no beta, Platt, or temperature map can represent $\Psi_{f,D}$, and no map fitted once per model can recover the true posterior of multiple images. 
In addition to $\Psi_{f,D}$, we propose a foreground-conditioned version of isotonic regression that has sufficient capacity to model $\Psi_{f,D}$ and improves on standard isotonic regression. 
Without any held-out labels or retraining, correcting with $\Psi_{f,D}$ alone consistently reduces NLL and ECE scores compared to raw outputs. Furthermore, applying a beta or isotonic map fitted on held-out data in conjunction with $\Psi_{f,D}$ is more effective than the respective fitted map alone. Both $\Psi_{f,D}$ and the foreground-conditioned isotonic regression improve the placement of uncertainty margins across three tumor segmentation tasks, measured by the sample-wise IoU of the 0.25--0.75 probability margin. 
\end{abstract}

%% file: sec/1_intro.tex
\section{Introduction}

Segmentation models are typically supervised with binary masks because they are easier to generate. Yet many downstream decisions, especially in high-stakes domains such as medicine, depend on the continuous confidence values the networks produce. In tumor segmentation, for example, the relevant quantity is not only whether a voxel is classified as tumor, but the probability that it belongs to the tumor region. Treatment margins and dose, e.g., in radiotherapy planning, can then be defined relative to a chosen probability level \citep{samarasinghe2021deep}. The same applies whenever a segmentation informs decisions that depend on uncertainty, such as monitoring lesion growth or determining whether a structure should be treated.
Despite this importance of calibrated network outputs, the reading as true posterior probabilities is often unavailable in practice. One important reason is the \emph{generalization gap}: even models trained with a proper scoring rule, such as CE, whose optimum is the true posterior, are miscalibrated on unseen data \citep{guo2017calibration}, and this miscalibration is often estimated and corrected via a single calibration map obtained from held-out data \citep[e.g.,][]{guo2017calibration,zadrozny2002transforming}.

However, models trained with compound segmentation losses are miscalibrated beyond the generalization gap because the optimum forced by such a compound loss does not sit at the posterior probability, even for a perfectly fitted model without generalization gap. Compound losses are standard in the field and used, e.g., by nnU-Net~\citep{isensee2021nnu}, the dominating framework for medical image segmentation, which combines cross-entropy (CE) plus soft dice as a loss function. We call this effect \emph{loss-induced} miscalibration. 
The outputs are shifted, and the shift is a deterministic function of the loss, obtained by balancing its two opposing gradients at the optimum. 

\begin{wrapfigure}[28]{r}{0.5\textwidth}
  \centering
  \includegraphics[width=0.48\textwidth]{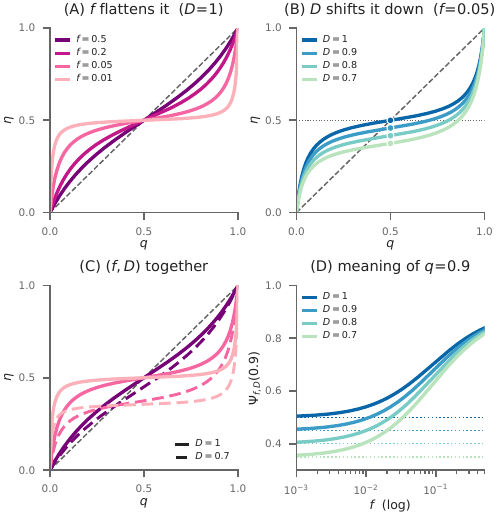}
  \caption{%
    \textbf{Post-hoc calibration maps for compound losses are image-dependent.} We derive a closed-form solution \eqref{eq:cedicelink} for calibrating the Dice+CE loss, parameterized by the foreground fraction $f$ and soft-Dice $D$.
    \textbf{(A)} $f$ flattens the map. \textbf{(B)} $D$ shifts the map downwards. \textbf{(C)} Examples for different $(f,D)$ pairs.
    \textbf{(D)} The map's value $\Psi_{f,D}(0.9)$ against $f$. 
  }
  \label{fig:imagedep}
\end{wrapfigure}

In this work, we derive a function that expresses the loss-induced miscalibration for the Dice+CE loss parameterized by two properties of the image. (1.) The foreground fraction $f$, defined by the predicted and ground truth foreground, and (2.) the Dice $D$, attained on the image. Figure~\ref{fig:imagedep} shows the family this produces. 
The image dependence of the shift is why a map fitted once per model cannot recover the per-image posterior.
For example, at the same fit quality $D = 0.9$, an output of $0.9$ carries a posterior of $0.69$ when a tenth of the image is foreground, and $0.50$ when a hundredth is. Consequently, the contour drawn at a chosen threshold is not the region whose posterior exceeds that threshold, and how far it misses depends on the image.

Furthermore, we propose a calibration map in closed form for CE\,$+$\,Dice (Sec.~\ref{sec:map}), and propose how to estimate $(f,D)$ from the model outputs alone (Sec.~\ref{sec:estimation}). Moreover, we define what a replacement of the map fitted on held-out data requires in order to replace the derived one (Sec.~\ref{sec:baselines}): (1.) The capacity to express the shape, and (2.) a parameterization that varies per image. Based on these insights, we develop an image-conditioned improvement for isotonic regression and beta calibration.

We evaluate the real-world applicability of the derived calibration map using NLL and expected calibration error across five datasets. Beyond this, we evaluate the post hoc calibration method to identify the label-derived $0.25$--$0.75$ posterior margin across three lesion datasets.

%% file: sec/2_related_work.tex
\section{Related work}
\label{sec:related}

The poor calibration of Dice-trained models has been established in prior work. \citet{mehrtash2020confidence} report substantial miscalibration relative to cross-entropy, \citet{bertels2021volume} trace a systematic volume bias, and
\citet{popordanoska2021relationship} connect that bias to calibration. Nordstr\"om et al. characterize the optima of Accuracy and Dice under label noise, show soft Dice's minimizers lie at the boundary of $[0,1]$ except on a single level set, adapt a calibrated surrogate to Dice, and give a thresholding rule recovering Dice-optimal decisions from a cross-entropy
model~\citep{nordstrom2020calibrated,nordstrom2022characterization,nordstrom2023marginal,nordstrom2023softdice}. \citet{lux2026beyond} propose a gradient-surgery for calibrating region-based losses, \citet{yeung2023calibrating} adapt the Dice loss to improve calibration, \citet{barfoot2024average} propose a loss to directly optimize for ECE, and \citet{liang2025calibrating} one built on signed distances. 
Temperature scaling~\citep{guo2017calibration}, isotonic regression~\citep{zadrozny2002transforming} and their relatives are the standard post hoc remedy and transfer to segmentation, with mixed results~\citep{kirscher2026rethinking}. The two have been compared since~\citet{niculescu2005predicting}. \citet{rousseau2025post} find isotonic regression and beta calibration effective and temperature scaling the weakest parametric method, and, because dataset-level calibration can hide per-subject miscalibration~\citep{jungo2020analyzing}, also score each image, where a fitted map improves most images but not all. \citet{ding2021local} go beyond one map per model and use a network trained on a held-out split to predict a temperature per image and, in their local variant, per voxel; \citet{kim2024uncertainty} scale per instance in classification. Selective scaling~\citep{wang2023calibrating} smooths the logits of predicted errors separately. 

Decomposing a loss into a proper loss and an invertible link is due to \citet{reid2010composite}. \citet{charoenphakdee2021focal} recover the posterior from a focal minimizer, \citet{komisarenko2024improving} show two temperature scalings bracket that transformation, and \citet{bao2020calibrated} take the framework towards calibrated surrogates for linear-fractional utilities. All of it treats \emph{pointwise} losses, whereas properties of the image define the link of the compound losses used in practice.

We correct the probability shift induced by the compound loss using an image-specific map, without retraining or held-out labels. This allows identical network scores to correspond to different posterior probabilities across images.

%% file: sec/3_links_from_gradients.tex
\section{Where a compound loss shifts the outputs}
\label{sec:links}

This section derives the closed-form function for the relation between the network's output and the true posterior probability given the foreground fraction $f$ and the attained Dice score $D$. Proofs are in Sup.~\ref{sec:proofs}. All terms and notations used throughout the paper are presented at the beginning of the Supplement, with descriptions and occurrences. 
We use the following notation. Given an image patch $x$, the label $Y_i$ at voxel $i$ is a random variable, with $\eta_i = \mathbb{P}(Y_i{=}1 \mid x)$ the posterior probability that $i$ is foreground; the network outputs $q_i \in (0,1)$ at every voxel as a function of the image alone; and training minimizes the conditional risk $R(q) = \mathbb{E}[L(q,Y) \mid x]$.

\subsection{The balance condition}
\label{sec:balance}

We decompose a binary loss $\ell(q, y) = y\,\ell_1(q) + (1-y)\,\ell_0(q)$ into its two branches $\ell_1(q)$, where the label is $1$, and $\ell_0(q)$, where the label is $0$, and write their derivatives with the sign of the direction in which a gradient step moves $q$,
\begin{equation}
  \underbrace{g_1(q) = -\ell_1'(q)}_{\text{how hard the loss pulls } q \text{ \emph{up}}},
  \qquad
  \underbrace{g_0(q) = \phantom{-}\ell_0'(q)}_{\text{how hard it pulls } q \text{ \emph{down}}}.
  \label{eq:pulls}
\end{equation}
A gradient step on a voxel with label $1$ raises $q$ in proportion to $g_1$, and on a voxel with label $0$ lowers it in proportion to $g_0$, so a voxel with posterior $\eta$ is subject to the pull up a fraction $\eta$ of the time and to the pull down otherwise.

\begin{proposition}[Pulls balance at the minimal risk]
\label{prop:link}
Let $R(q) = \eta\,\ell_1(q) + (1-\eta)\,\ell_0(q)$ be the risk at a voxel with posterior $\eta$. If $R$ is minimized at an interior $q^\ast$, then
\begin{equation}
  \underbrace{\eta\;g_1(q^\ast)}_{\text{expected pull up}}
  \;=\;
  \underbrace{(1-\eta)\;g_0(q^\ast)}_{\text{expected pull down}},
  \label{eq:balance}
\end{equation}
and therefore (Sup.~\ref{sec:proofs}) 
\begin{equation}
  \boxed{\;\;
  \eta \;=\; \Psi(q^\ast) \;=\; \frac{g_0(q^\ast)}{g_1(q^\ast) + g_0(q^\ast)}.
  \;\;}
  \label{eq:psi}
\end{equation}
\end{proposition}

We call $\Psi \colon q \mapsto \eta$ the \emph{calibration map}; in the composite-loss view of \citet{reid2010composite} it is the inverse link. For a pointwise loss, it is the posterior-recovering transformation described in \citet{charoenphakdee2021focal}.

\subsection{What a region term adds}
\label{sec:region}

Compound losses add a region term ($L^r$) to a pointwise one ($L^p$) with the compound loss being $L = L^{\mathrm{p}} + L^{\mathrm{r}}$. Therefore, $L$'s gradient at voxel $j$ no longer depends only on $j$, and Proposition~\ref{prop:link} does not apply directly. Let $N$ be the number of voxels in the patch the loss is computed on, $P = \sum_i q_i$ the predicted foreground mass, and $S_Y = \sum_i Y_i$ and $I_Y = \sum_i q_i Y_i$ the ground truth masks volume and its intersection with the output. Soft Dice couples all voxels through these global sums. Differentiating soft dice at voxel $j$ yields:
\begin{equation}
  N\,\frac{\partial L^{\mathrm{r}}}{\partial q_j} =
  \begin{cases}
    -a(Y), & Y_j = 1,\\
    +b(Y), & Y_j = 0,
  \end{cases}
  \qquad
  a(Y) = \frac{2-D_Y}{2f_Y}, \quad b(Y) = \frac{D_Y}{2f_Y},
  \label{eq:ab}
\end{equation}
where $f_Y = (P+S_Y)/2N$ is the mean of the predicted and the true foreground fraction, and $D_Y = 2I_Y/(P+S_Y)$ is the soft Dice attained against the mask. The $1/N$ matches CE's per-voxel mean and cancels from \eqref{eq:psi}, so the patch size never enters the map. The mask is a random variable, so the two region pulls are too. To obtain a calibration map for compound losses, we add these global terms to the pointwise gradients.

\begin{proposition}[Region pulls]
\label{prop:exact}
At a stationary point of $R$, every voxel $j$ satisfies Eq.~\eqref{eq:balance} with
$g_1 = g_1^{\mathrm{p}} + a_j$ and $g_0 = g_0^{\mathrm{p}} + b_j$, where
$a_j = \mathbb{E}[\,a(Y) \mid x,\, Y_j = 1\,]$ and $b_j = \mathbb{E}[\,b(Y) \mid x,\, Y_j = 0\,]$.
\end{proposition}

The map we derive evaluates the two pulls at the mean sums instead, $S = \sum_i \eta_i$ and
$I = \sum_i q_i\eta_i$,
\begin{equation}
  g_1 = g_1^{\mathrm{p}} + a,
  \qquad
  g_0 = g_0^{\mathrm{p}} + b,
  \qquad
  a = \frac{2-D}{2f}, \quad b = \frac{D}{2f},
  \label{eq:compound}
\end{equation}
with $f = (P+S)/2N$ and $D = 2I/(P+S)$. Unless stated otherwise, $f$ and $D$ denote these two quantities of a patch: $f$ is the mean of its predicted and its expected true foreground fraction, and $D$ the soft Dice between the output and the posterior. The sum $a + b = 1/f$ does not depend on $D$, so halving the object doubles the sum of the two region pulls. The attained Dice divides this sum between the two region pulls, with $a = b$ if and only if $D = 1$, and an imperfect model has $a > b$: its foreground is pulled up harder than its background is pulled down.

\subsection{The closed form for CE+Dice}
\label{sec:map}
\label{sec:cedice}

Here we give the closed form for CE+Dice, the most widely used combination. The same construction yields the calibration maps of other compound losses. We show other examples in Sup.~\ref{sec:suppl:lossvar}. Substituting CE's pulls $1/q$ and $1/(1-q)$ plus the two constants of Eq.~\eqref{eq:compound} into Eq.~\eqref{eq:psi} yields a closed form.

\begin{proposition}[Closed form]
\label{prop:cedice}
For $L = \mathrm{CE} + \mathrm{Dice}$ at a stationary point with the pulls Eq.~\eqref{eq:compound} at foreground fraction $f$ and attained Dice $D$,
\begin{equation}
  \boxed{\;
  \eta \;=\; \Psi_{f,D}(q) \;=\;
  \frac{q\left[\,f + \tfrac{1}{2}D\,(1-q)\,\right]}{f + q(1-q)}
  \;}
  \label{eq:cedicelink}
\end{equation}
for every $q \in (0,1)$.
\end{proposition}

\emph{The role of $f$ and $D$.} As the object grows, the region term weakens, and $\Psi$ relaxes towards $q$ without reaching it, since $f \leq 1$ keeps $a + b = 1/f$ at least $1$. As $f \to 0$, the map tends to $D/2$, a constant independent of the output. The map is symmetric only in the perfect Dice case: $\Psi_{f,D}(1-q) = 1 - \Psi_{f,D}(q)$ for all $q$ if and only if $D = 1$. A model achieving perfect Dice is overconfident symmetrically about $\tfrac12$. Figure~\ref{fig:imagedep} shows examples of maps for different pairs of $(f,D)$.

\emph{The optimal decision threshold moves.} $\Psi_{f,D}(\tau_{f,D}) = \tfrac12$ at the root $\tau_{f,D} \in (0,1)$ of $(1-D)\,q^2 + (2f - 1 + D)\,q - f = 0$, which equals $\tfrac12$ if and only if $D = 1$, so thresholding at $0.5$ does not threshold at $\eta = \tfrac12$ unless the model is perfect. The discrepancy grows as the object shrinks, at $D = 0.9$ the output corresponding to $\eta = \tfrac12$ is $0.71$ when $f = 0.05$ and $0.91$ when $f = 0.01$. Empirical work also finds $0.5$ a poor threshold~\citep{bice2021sensitivity,hussein2023study} without computing a per-image value.

\subsection{Assumptions}

\begin{remark}[Necessary assumptions]
\label{rem:linear}
The approximation we make regarding the mean sums, $S = \sum_i \eta_i$ and $I = \sum_i q_i\eta_i$, is exact when the mask's volume does not vary given the image, and when the Dice is computed against the marginal labels $\eta$ rather than against sampled masks~\citep{nordstrom2023softdice}. Otherwise, Eq.~\eqref{eq:compound} is an approximation whose error grows with the spread of the volume (first-order expression in Sup.~\ref{sec:suppl:volfluct}, Eq.~\eqref{eq:firstorder}). Supplement \ref{sec:suppl:volfluct} measures the approximation with a controlled volume spread against a known posterior. The map still removes $85$--$89\%$ of the shift when the volume's spread reaches 50\%. On KiTS, a model trained on the mask of a randomly drawn annotator, whose volume varies as the annotators' do, still has its ECE and cross-entropy at least halved by the map (Sup.~\ref{sec:suppl:annotators}). Moreover, we assume that the outputs are at a stationary point of the conditional risk at every voxel. We do not expect these assumptions to hold perfectly in real-world applications, but we find empirically that we are close enough to the idealized setting for the assumptions to remain useful. Section~\ref{sec:estimation} estimates $(f,D)$ for a patch at inference time.

\end{remark}

%% file: sec/4_f_D_estimation.tex
\section{Estimating $f$ and $D$ at inference time}
\label{sec:estimation}
Section~\ref{sec:links} derives the shift that is loss optimal and that the shape of the shift can be parameterized by $f$ and $D$. This section tries to answer if networks can adapt their outputs depending on $f$ and $D$ of a patch at hand. At inference time, no labels exist, hence $S$ and $I$ can only be \emph{estimated} by a model. A shift of the outputs is therefore governed by the $f$ and $D$ that a model expects for an image at hand.

\paragraph{Can models estimate $f$ and $D$?}
A network that cannot estimate the foreground fraction $f$ and the fit quality $D$ of its own prediction produces the same output for every voxel of posterior $\eta$. It settles where the pulls balance across the entire training patch stream and cannot adapt in an image-dependent manner. For the fixed-size patches for nnU-Net, that stream acts as one \emph{concatenated} image, and the loss-optimal pair is its pooled statistics,
\begin{equation}
  f^\star = \frac{1}{|K|}\sum_{k \in K} \frac{P_k + S_k}{2N}, \qquad
  D^\star = \frac{2\sum_{k \in K} I_k}{\sum_{k \in K} \left(P_k + S_k\right)},
  \qquad K = \{k : S_k > 0\},
  \label{eq:fDstar}
\end{equation}
with $P_k$ and $I_k$ measured from the model's outputs. Sup. \S\ref{sec:suppl:variants} derives \eqref{eq:fDstar}.

For networks to shift their output based on the per-image $f$ and $D$, they need access to global statistics. This access is given for most commonly used networks, e.g., via a global receptive field (in deep U-Nets) or via instance norm (in nnUNet). We empirically show that common network architectures are capable of the required estimation in Sup.~\ref{sec:suppl:mechanism}.

At inference time, the labels needed to compute $S$ and $I$ are unavailable. However, their expectation is known by Prop.~\ref{prop:cedice}: $\mathbb{E}[Y_i \mid x] = \Psi_{f,D}(q_i)$, i.e., exactly the posterior returned by the map. Replacing $Y_i \mapsto \Psi_{f,D}(q_i)$ and $q_i Y_i \mapsto q_i\Psi_{f,D}(q_i)$ closes the two definitions of Eq.~\eqref{eq:compound} into a pair in $(f,D)$ alone,
\begin{equation}
  f = \frac{1}{2N} \sum_i \bigl[\,q_i + \Psi_{f,D}(q_i)\,\bigr],
  \qquad
  D = \frac{2 \sum_i q_i\,\Psi_{f,D}(q_i)}{\sum_i q_i + \sum_i \Psi_{f,D}(q_i)},
  \label{eq:fdfixed}
\end{equation}
whose fixed point is the pair consistent with the outputs under Rem.~\ref{rem:linear}. A network that sees only the image can depend on the label sums $S$ and $I$ only through their expectation given the image, which Eq.~\eqref{eq:fdfixed} uses in place of the labels. On held-out labels, its $f$ is within $6\%$ and its $D$ within $0.06$ of the label-measured pair on nine of ten models (Sup.~Table~\ref{tab:eq13}). We solve for $f$ and $D$ using a root-finder in the box $f \in (0, 0.99)$, $D \in (10^{-3}, 1)$ started at $(0.1, 0.75)$. Eq.~\eqref{eq:fdfixed} has exactly one solution with $f, D > 0$, and it lies in $\bar q/2 \le f \le (\bar q + 1)/2$, with $\bar q$ the mean output (Prop.~\ref{prop:oneroot}, Sup.~\ref{sec:suppl:variants}), so a converged solve returns the same pair from any starting point. The root-finder does not converge on $6$ of the $833$ patches of Table~\ref{tab:heldout}, which are scored at the raw output.

\paragraph{Batch pooled Dice loss.}
Where nnU-Net's planner sets \texttt{batch\_dice}, the Dice loss is computed over the $B$ patches of a batch as a single concatenated image, of fraction $f_{\mathrm{avg}} = \tfrac1B(f + \Sigma_f)$, with $f$ the image's own value from Eq.~\eqref{eq:fdfixed} and $\Sigma_f$ the sum over its $B{-}1$ training partners. The region pulls scale as $1/f_{\mathrm{avg}}$, and averaging them over the partners gives
\begin{equation}
  f_{\mathrm{eff}} \;=\; 1\big/\mathbb{E}\!\left[\,1/f_{\mathrm{avg}}\,\right],
  \qquad
  D_{\mathrm{eff}} \;=\; f_{\mathrm{eff}}\;\mathbb{E}\!\left[\,D_{\mathrm{batch}}/f_{\mathrm{avg}}\,\right],
  \label{eq:feff}
\end{equation}
with $D_{\mathrm{batch}}$ the Dice of the concatenated batch. The image's own pair thus enters at a weight of $1/B$, so pooling dilutes the image dependence (Sup.~\ref{sec:suppl:pooled}). Strictly, $\Psi(f_{\mathrm{eff}}, D_{\mathrm{eff}})$ should stand in for the labels in Eq.~\eqref{eq:fdfixed}, one coupled fixed point; it moves $f_{\mathrm{eff}}$ by a median of under $2\%$ and $D_{\mathrm{eff}}$ by $0.01$--$0.04$ (Sup.~\ref{sec:suppl:pooled}).

\paragraph{The procedure, in short.} Once per model trained with a pooled Dice, collect the per-patch $f_k$, $P_k$ and $I_k$ of the training patches the sampler draws. Per test image, solve Eq.~\eqref{eq:fdfixed} for the image's own $(f, D)$, blend it with the $B{-}1$ training partners by Eq.~\eqref{eq:feff}, which at $B = 1$ returns it unchanged, and map every voxel through $\Psi(f_{\mathrm{eff}}, D_{\mathrm{eff}})$ of Eq.~\eqref{eq:cedicelink}.

%% file: sec/5_compound_segmentation_losses.tex
\section{Fitted calibration maps}
\label{sec:baselines}

In practice, post hoc calibration is used even for models trained with proper scoring rules, such as CE, to compensate the miscalibration from imperfect generalization. This motivates fitting both sources of miscalibration jointly where enough held-out labeled data is available. A fitted map that can replace $\Psi$ must meet two requirements. (1.) The capacity to express the shape of $\Psi$, and (2.) a parameterization that varies per image.

\emph{Capacity.} Beta calibration~\citep{kull2017beta,kull2019beyond}, the standard parametric family, which contains Platt and temperature scaling as special cases, can only move steepness from one end of the range to the other, whereas $\Psi_{f,D}$ is steeper than the identity at both ends: $\Psi(q)/q \to \lambda_0 = 1 + D/2f$ as $q \to 0$ and $(1-\Psi(q))/(1-q) \to \lambda_1 = 1 + (2-D)/2f$ as $q \to 1$, so $\lambda_0\lambda_1 > 1$.

\begin{proposition}[Shape]
\label{prop:shape}
A beta map, $\operatorname{logit}\mu = c + \alpha\log q - \beta\log(1-q)$, has finite non-zero end slopes only when $\alpha = \beta = 1$. It is then the shift $\sigma(\operatorname{logit} q + c)$, whose end slopes multiply to exactly $1$. Hence no beta map, and therefore no Platt map and no temperature, equals $\Psi_{f,D}$ at any $(f,D)$.
\end{proposition}

\begin{wrapfigure}{r}{0.5\textwidth}
  \centering
  \includegraphics[width=0.48\textwidth]{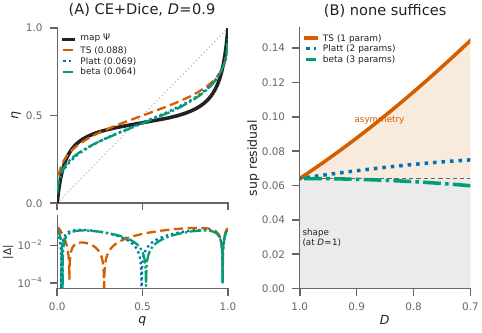}
  \caption{%
    \textbf{No member of the beta family represents the map.} \textbf{(A)} best-case fit per family to CE\,$+$\,Dice at $D = 0.9$, $f = 0.05$, with the residual beneath.
    \textbf{(B)} the residual each family attains against $D$. Temperature and Platt scaling pay for the asymmetry as $D$ falls; the full beta family absorbs it and stays at the shape floor of $D = 1$.
  }
  \label{fig:tsplatt}
\end{wrapfigure}

Temperature and Platt scaling also miss the asymmetry of $\Psi$ at $D < 1$ (Sec.~\ref{sec:map}), so their error grows as $D$ falls, while beta absorbs the asymmetry but not the shape (Figure~\ref{fig:tsplatt}).

\emph{Image dependence.} By Eq.~\eqref{eq:cedicelink}, the maps of two images with different $f$ and the same $D$ differ at every output except $0$, $1$, and the fixed point $D/2$ (Figure~\ref{fig:imagedep}.D).

\begin{proposition}[Image dependence]
\label{prop:imagedep}
Let $m$ be any map of $q$ alone. On one of two images with pairs $(f,D)$ and $(f',D')$,
$|m(q) - \eta| \geq \tfrac12\,|\Psi_{f,D}(q) - \Psi_{f',D'}(q)|$ at output $q$.
\end{proposition}

Isotonic regression~\citep{ayer1955empirical,zadrozny2002transforming}, the nonparametric fit over monotone maps, can represent $\Psi_{f,D}$ at any fixed $(f,D)$, since the map is monotone in $q$, but by Proposition~\ref{prop:imagedep} one map per model, fitted on a population of images, cannot recover the per-image posterior.

\paragraph{Image-conditioned fitted maps.} To account for the image dependence, we propose to condition isotonic regression and beta calibration on the $f$ that $\Psi$ uses, estimated from the outputs by Eq.~\eqref{eq:fdfixed} and blended by Eq.~\eqref{eq:feff} if the Dice is pooled. For a test image with estimate $f$, every training voxel is weighted by $\exp\!\bigl(-(\log f_k - \log f)^2/2h^2\bigr)$, the proximity of its patch's $f_k$ to $f$ in $\log f$, and each family is fitted as before on the weighted voxels and applied to that image only. For $h \to \infty$, both reduce to one map per model, for $h \to 0$ to one map per image. We fix $h = 1$, a factor $e$ in $f$, for every model (Sup.~\ref{sec:suppl:protocol}). Both variants need labeled cases across the range of $f$. Conditioning on the estimated $D$ alone stays close to one map per model, and on $(f, D)$ close to $f$ alone (Sup.~\ref{sec:suppl:condvar}).

%% file: sec/6_experiments.tex
\section{Experiments}
\label{sec:experiments}

First, we evaluate the calibration results through the following questions. (1.) Does $\Psi$ improve real model outputs without held-out labels? (2.) Do image-dependent $f$ and $D$ estimates improve compared to fixed values? (3.) How can both sources of miscalibration be corrected? (4.) Does conditioning the fitted maps on $f$ improve compared to one map per model? 

\emph{A note on the evaluation.} ECE is a population statistic, so a map matching $\mathbb{E}[Y \mid q]$ over all cases scores zero on it without being right on any image~\citep{jungo2020analyzing}, whereas $\Psi$ targets the posterior of each image. NLL is a proper score averaged per case, so Table~\ref{tab:heldout}'s NLL is per image and cannot collapse to zero for $\mathbb{E}[Y \mid q]$.

Second, we test the utility of $\Psi$ and the proposed conditioned isotonic regression in identifying the 0.25-0.75 posterior probability margin for lesion datasets, estimated from the ground-truth labels. 

\input{tables/tab_heldout_fp}

\subsection{Setup}
\label{sec:exp:setup}

We use nnU-Net~v2~\citep{isensee2021nnu} unmodified on fold~0 of five tasks, spleen, pancreas, colon, and liver tumor from the Medical Segmentation Decathlon~\citep{antonelli2022medical}, and the kidney tumor of KiTS23~\citep{heller2023kits21}, in both planned 3D configurations, each with a single foreground channel. The loss is the default \texttt{DC\_and\_CE\_loss} with \texttt{do\_bg=False}, the CE\,$+$\,soft-Dice objective of Sec.~\ref{sec:cedice}, under deep supervision, whose auxiliary heads leave Eq.~\eqref{eq:cedicelink} at the output head unchanged (Sup.~\ref{sec:suppl:protocol}). The planner sets \texttt{batch\_dice} to \texttt{False} for \texttt{3d\_lowres} and \texttt{True} for \texttt{3d\_fullres}, so the region pulls $a$ and $b$ are computed from the patch alone in the first and from the whole batch in the second. We report ECE ($15$ uniform bins) and NLL on an evaluation region around the model's predicted foreground, so that the confidently empty background does not dominate the results (Sup.~\ref{sec:suppl:roi}). Recomputed on a region that also contains the foreground the model missed, $\mathrm{dilate}(\{q > \tfrac12\} \cup \{y = 1\}, r{=}3)$, $\Psi(f_{\mathrm{eff}}, D_{\mathrm{eff}})$ still improves on the raw output on all ten models in both metrics (Sup.~\ref{sec:suppl:lyregion}). Baselines are temperature, Platt, beta, and isotonic fitted leave-one-case-out on the evaluation labels, and the image-based temperature scaling (IBTS) of \citet{ding2021local}. For this method, a 3D network reads the logit map and the image and predicts one temperature per patch. The prediction models are trained using NLL on the other cases, following the same leave-one-case-out protocol. IBTS is only evaluated on the four models with a held-out split large enough to train the 3D model (Sup.~\ref{sec:suppl:ibts}).

\subsection{Calibration results}

\emph{Does $\Psi$ improve real model outputs without held-out labels?}
\label{sec:exp:main}
We evaluate whether the map improves calibration for inferred image patches (Table~\ref{tab:heldout}, block 1). Calibration improves on all ten models, and on both metrics. ECE falls by $1.3$--$4.5\times$ and NLL by $1.2$--$2.5\times$ on the ten models. The map also improves both metrics on all five folds of the colon, liver and KiTS models and on an external liver cohort (Sup.~\ref{sec:suppl:generalization}). NLL improves alongside ECE. Since a flattening towards the base rate can improve both, recovery of the posterior itself is tested where the posterior is known (Sup.~\ref{sec:suppl:fsweep}, Sup.~\ref{sec:suppl:volfluct}).

\emph{Do image-dependent $f$ and $D$ estimates improve compared to fixed values?}
\label{sec:exp:variants}
By default, we read both scalars from the image by solving Eq.~\eqref{eq:fdfixed}, then blend them through Eq.~\eqref{eq:feff}, for models where the Dice is pooled. Holding the functional form fixed and varying only $f$ and $D$ measures how much image dependence the real models carry. Replacing $D_{\mathrm{eff}}$ by the pooled constant $D^\star$ has relatively little impact on the organ models and decreases performance up to $0.04$ of ECE on the lesion models (Table~\ref{tab:heldout}, block 1). Pinning both scalars at the loss-optimal pair of Eq.~\eqref{eq:fDstar} gives one map per model, without image dependence. This single monotone map still cuts ECE by $1.2$--$1.7\times$, but a per-image $f$ improves on it on nine of ten models by each metric, most on Liver f and KiTS f.

\emph{How can both sources of miscalibration be corrected?}
\label{sec:exp:residual}
At inference time, the miscalibration from imperfect generalization adds to the one induced by the loss. The miscalibration induced by the loss survives perfect training, and Eq.~\eqref{eq:cedicelink} removes it without held-out labels. The miscalibration from imperfect generalization arises because the model fits its training data rather than the population, and only held-out labels can reveal it (Sup.~\ref{sec:suppl:ts}). Block 3 of Table~\ref{tab:heldout} shows that fitting an isotonic/beta map after $\Psi$ beats fitting it directly in most cases. Isotonic regression benefits from the image dependence that $\Psi$ provides, and beta calibration from both this image dependence and the functional form of $\Psi$.

\begin{figure}[t]
  \centering
  \includegraphics[width=\textwidth]{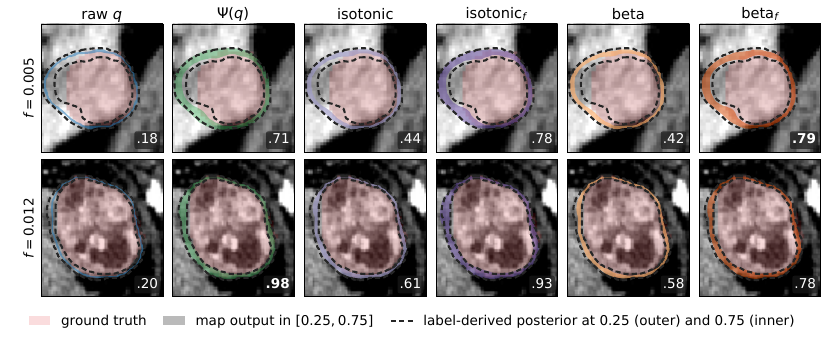}
  \caption{\textbf{Uncertainty margins on two KiTS lesions.} Our proposed maps better match the reference posterior contours. Each panel fills the voxels a map produces between the thresholds $0.25$ and $0.75$. The dashed contours mark the label-derived posterior at $0.25$ and $0.75$. The number in each image is the IoU of Table~\ref{tab:operating:main}, computed on a window around the lesion. Rows: two lesions of different sizes, $f$ the label fraction of the patch around them.}
  \label{fig:fspan}
\end{figure}

\emph{Does conditioning the fitted maps on $f$ improve compared to one map per model?}
\label{sec:exp:image}
With abundant labels, a fitted map that corrects both sources of miscalibration at once may be the best configuration. We therefore condition the isotonic and beta maps on $f$. This improves on the unconditioned variants for both families, by NLL more consistently than by ECE (block 4, bold). IBTS \citep{ding2021local}, trained on the four splits large enough for it, shows mixed results, improving 2/4 NLL results and 2/4 ECE results.

\emph{More than one foreground channel.}
\label{sec:exp:multiclass}
With $C$ foreground channels, the soft Dice is averaged over channels and the softmax couples them, so the balance condition has one coupled solution, which reduces to Eq.~\eqref{eq:cedicelink} at $C = 1$ (Sup.~\ref{sec:suppl:multiclass}). On pancreas and liver ($C = 2$) and KiTS23 ($C = 3$) $\Psi$ lowers NLL on all six columns by $14\%$ to $58\%$ (Sup.~Table~\ref{tab:multiclass}).

\subsection{Uncertainty margins}
\label{sec:exp:operating}
A threshold on a probability map selects a region, and between two thresholds, it leaves a margin of voxels that are differently classified. We compare post hoc calibration methods using the IoU of the margin, ranging from outputs of $0.25$ to $0.75$, and the margin of the label-derived posterior at the same thresholds per patch across the six lesion models, where the margin represents a clinically relevant area. The margin from the raw output only yields an IoU of $0.10$ to $0.18$ (Table~\ref{tab:operating:main}, Figure~\ref{fig:fspan}). The label-free map raises this to $0.34$ to $0.47$, higher than both beta and isotonic fitted as one map per model on held-out labels, on all six models (significantly on five). Conditioning on $f$ raises the mean IoU on all six models for isotonic and on five for beta, significantly on four models for each family. Applied unchanged to an external cohort (CRLM), with the fitted maps transferred from MSD, the label-free map is the best map on both liver models ($0.35$ and $0.26$, against at most $0.18$ and $0.22$ for beta and isotonic regression).

\input{tables/tab_operating_main}

%% file: tables/tab_heldout_fp.tex
\begin{table}[h]
  \centering\small
  \setlength{\tabcolsep}{2pt}
  \resizebox{\textwidth}{!}{%
  \begin{tabular}{lcccccccccccccccccccc}
    \toprule
    & \multicolumn{2}{c}{Panc. l}
    & \multicolumn{2}{c}{Panc. f}
    & \multicolumn{2}{c}{Spleen l}
    & \multicolumn{2}{c}{Spleen f}
    & \multicolumn{2}{c}{KiTS l}
    & \multicolumn{2}{c}{KiTS f}
    & \multicolumn{2}{c}{Colon l}
    & \multicolumn{2}{c}{Colon f}
    & \multicolumn{2}{c}{Liver l}
    & \multicolumn{2}{c}{Liver f} \\
    \cmidrule(lr){2-3}\cmidrule(lr){4-5}\cmidrule(lr){6-7}\cmidrule(lr){8-9}\cmidrule(lr){10-11}\cmidrule(lr){12-13}\cmidrule(lr){14-15}\cmidrule(lr){16-17}\cmidrule(lr){18-19}\cmidrule(lr){20-21}
    method & ECE & NLL & ECE & NLL & ECE & NLL & ECE & NLL & ECE & NLL & ECE & NLL & ECE & NLL & ECE & NLL & ECE & NLL & ECE & NLL \\
    \midrule
    \rowcolor{blkA} \multicolumn{21}{l}{\emph{no held-out labels: nothing is fitted}\;\footnotesize(bold: best in this block)} \\
    raw output & .128 & .866 & .161 & .902 & .030 & .163 & .059 & .242 & .105 & .718 & .173 & .872 & .170 & 1.373 & .177 & 1.175 & .116 & 1.149 & .242 & 1.369 \\
    $\Psi(f^{\star}, D^{\star})$ & .074 & .443 & .099 & .489 & \textbf{.017} & .110 & .042 & .184 & .077 & .406 & .126 & .599 & .112 & .670 & .120 & .589 & .086 & \textbf{.742} & .208 & .897 \\
    $\Psi(f_{\mathrm{eff}}, D^{\star})$ & \textbf{.068} & \textbf{.425} & \textbf{.070} & \textbf{.434} & .018 & .105 & \underline{\textbf{.035}} & \underline{\textbf{.172}} & .045 & .306 & \textbf{.072} & \textbf{.422} & \textbf{.090} & \textbf{.612} & \textbf{.096} & .482 & .082 & .752 & .151 & .693 \\
    $\Psi(f_{\mathrm{eff}}, D_{\mathrm{eff}})$ & \textbf{.068} & .426 & .072 & .435 & .018 & \textbf{.104} & .047 & .194 & \textbf{.023} & \textbf{.289} & .074 & .435 & \textbf{.090} & .622 & .097 & \textbf{.479} & \textbf{.079} & .753 & \textbf{.110} & \textbf{.666} \\
    \addlinespace
    \rowcolor{blkB} \multicolumn{21}{l}{\emph{fitted on held-out labels, one map per model}\;\footnotesize(bold: best in this block)} \\
    $\Psi$, $(f,D)$ fitted & .053 & .376 & .036 & .402 & .013 & .111 & \textbf{.037} & \textbf{.175} & .057 & .348 & \textbf{.065} & .476 & .075 & .458 & .093 & .487 & .084 & .717 & .153 & .674 \\
    temperature & .066 & .357 & .053 & .414 & .017 & .116 & .040 & .180 & .038 & .302 & .086 & .463 & .058 & \textbf{.421} & \underline{\textbf{.055}} & \underline{\textbf{.433}} & .073 & .441 & .134 & \textbf{.574} \\
    Platt & .063 & .357 & .053 & .417 & .014 & .117 & .038 & .184 & .038 & .302 & .082 & .462 & .043 & .428 & .110 & .439 & .075 & \textbf{.438} & .140 & .595 \\
    beta & .055 & .356 & .059 & .418 & .011 & .113 & .046 & .195 & .035 & .301 & .083 & .464 & \textbf{.042} & .431 & .111 & .486 & .074 & .445 & \textbf{.124} & .585 \\
    isotonic & \underline{\textbf{.026}} & \textbf{.334} & \textbf{.030} & \textbf{.400} & \textbf{.005} & \textbf{.107} & \textbf{.037} & .184 & \textbf{.033} & \textbf{.300} & .069 & \textbf{.460} & .055 & .427 & .108 & .542 & \textbf{.063} & .450 & .130 & .664 \\
    \addlinespace
    \rowcolor{blkC} \multicolumn{21}{l}{\emph{a fitted map chained after $\Psi$}\;\footnotesize(bold: beats the same family unchained)} \\
    beta $\circ$ $\Psi(f_{\mathrm{eff}}, D_{\mathrm{eff}})$ & \textbf{.036$^{*}$} & \textbf{.338$^{*}$} & \textbf{.029} & \textbf{.396$^{*}$} & \underline{\textbf{.004}} & \textbf{.097$^{*}$} & .048 & .200 & \textbf{.016} & \underline{\textbf{.252$^{*}$}} & \underline{\textbf{.041}} & \textbf{.416} & .052 & \textbf{.422} & \textbf{.087} & \textbf{.452} & \textbf{.062} & .485 & \underline{\textbf{.091}} & \underline{\textbf{.560}} \\
    isotonic $\circ$ $\Psi(f_{\mathrm{eff}}, D_{\mathrm{eff}})$ & .027 & \underline{\textbf{.333}} & \underline{\textbf{.024}} & \underline{\textbf{.389}} & \underline{\textbf{.004}} & \underline{\textbf{.095}} & .064 & .213 & \textbf{.023} & \textbf{.255$^{*}$} & \textbf{.047} & \textbf{.414} & \textbf{.046} & \underline{\textbf{.417}} & \textbf{.093} & \textbf{.443} & \underline{\textbf{.050}} & \textbf{.408} & \textbf{.098} & \textbf{.603} \\
    \addlinespace
    \rowcolor{blkD} \multicolumn{21}{l}{\emph{fitted on held-out labels, conditioned on the image}\;\footnotesize(bold: beats the same family unconditioned)} \\
    IBTS~\citep{ding2021local} & \textbf{.047$^{*}$} & .358 & .057 & .415 & --- & --- & --- & --- & .044 & \textbf{.289} & \textbf{.065} & \textbf{.436} & --- & --- & --- & --- & --- & --- & --- & --- \\
    beta$_{f}$ & .055 & .356 & \textbf{.056} & \textbf{.416} & .012 & \textbf{.112} & \textbf{.043} & \textbf{.191} & \textbf{.028} & \textbf{.273$^{*}$} & \textbf{.058} & \textbf{.419} & \underline{\textbf{.033}} & \textbf{.429} & \textbf{.085} & \textbf{.476} & \textbf{.073} & \underline{\textbf{.379}} & .140 & .617 \\
    isotonic$_{f}$ & .027 & .334 & \textbf{.028} & \textbf{.397$^{*}$} & .006 & \textbf{.105} & .041 & \textbf{.183} & \underline{\textbf{.015}} & \textbf{.263$^{*}$} & \textbf{.044} & \underline{\textbf{.405}} & \textbf{.047} & \textbf{.422} & \textbf{.084} & \textbf{.532} & .071 & \textbf{.432} & \textbf{.123} & .666 \\
    \midrule
    hard Dice at $0.5$ & \multicolumn{2}{c}{.828} & \multicolumn{2}{c}{.796} & \multicolumn{2}{c}{.970} & \multicolumn{2}{c}{.928} & \multicolumn{2}{c}{.837} & \multicolumn{2}{c}{.783} & \multicolumn{2}{c}{.755} & \multicolumn{2}{c}{.658} & \multicolumn{2}{c}{.725} & \multicolumn{2}{c}{.667} \\
    sd $\log f$ (sampler) & \multicolumn{2}{c}{.48} & \multicolumn{2}{c}{.51} & \multicolumn{2}{c}{.44} & \multicolumn{2}{c}{.45} & \multicolumn{2}{c}{1.76} & \multicolumn{2}{c}{1.56} & \multicolumn{2}{c}{1.10} & \multicolumn{2}{c}{1.03} & \multicolumn{2}{c}{2.02} & \multicolumn{2}{c}{2.16} \\
    cases improved, ECE$_{\mathrm{case}}$ & \multicolumn{2}{c}{79\%} & \multicolumn{2}{c}{80\%} & \multicolumn{2}{c}{89\%} & \multicolumn{2}{c}{78\%} & \multicolumn{2}{c}{67\%} & \multicolumn{2}{c}{75\%} & \multicolumn{2}{c}{78\%} & \multicolumn{2}{c}{75\%} & \multicolumn{2}{c}{76\%} & \multicolumn{2}{c}{100\%} \\
    cases improved, NLL & \multicolumn{2}{c}{98\%} & \multicolumn{2}{c}{98\%} & \multicolumn{2}{c}{100\%} & \multicolumn{2}{c}{89\%} & \multicolumn{2}{c}{95\%} & \multicolumn{2}{c}{87\%} & \multicolumn{2}{c}{100\%} & \multicolumn{2}{c}{92\%} & \multicolumn{2}{c}{100\%} & \multicolumn{2}{c}{100\%} \\
    \bottomrule
  \end{tabular}%
  }
  \caption{Main results. We evaluate our proposed calibration map $\Psi$ without fitting on held-out data (block 1), compare it with approaches fitted on held-out data (block 2), combine it with them (block 3), and condition fitted maps on the foreground fraction $f$ (block 4). 
  l/f: nnU-Net's low- and full-resolution 3D configurations. IBTS needs a held-out split large enough to train its network. Marks have different meanings in the different blocks (stated in the block header). Underline is the column's best overall result. In the last two blocks, a star marks $p<.01$ for that block's own comparison over cases, by an exact sign-flip permutation for NLL and a paired bootstrap for ECE. Supplement \ref{sec:suppl:protocol} provides further experimental details. The last four rows describe: the model's hard Dice at $0.5$ on the scored patches, $\mathrm{sd}\log f$ over the patches nnU-Net's sampler draws (Sup.~Table~\ref{tab:fspread}), and the fraction of cases on which $\Psi(f_{\mathrm{eff}}, D_{\mathrm{eff}})$ lowers ECE and NLL against the raw output, with ECE computed inside each case (Sup.~\ref{sec:suppl:protocol}).
  }
  \label{tab:heldout}
\end{table}

%% file: tables/tab_operating_main.tex
\begin{table}[t]
  \centering\small
  \setlength{\tabcolsep}{5pt}
  \begin{tabular}{lrrccccc}
    \toprule
    & & & \multicolumn{2}{c}{one map per model} & \multicolumn{3}{c}{image-dependent} \\
    \cmidrule(lr){4-5}\cmidrule(lr){6-8}
    model & $n$ & raw & beta & isotonic & $\Psi(f_{\mathrm{eff}}, D_{\mathrm{eff}})$ & isotonic$_f$ & beta$_f$ \\
    \midrule
    KiTS l     & 141 & $.14_{\pm .03}$ & $.26_{\pm .03}$ & $.30_{\pm .03}$ & $\mathbf{.42}_{\pm .04}^\ast$ & $.34_{\pm .03}$ & $.35_{\pm .04}^\ast$ \\
    KiTS f     & 133 & $.17_{\pm .02}$ & $.28_{\pm .03}$ & $.28_{\pm .03}$ & $.34_{\pm .03}^\ast$ & $\mathbf{.40}_{\pm .03}^\ast$ & $.34_{\pm .03}^\ast$ \\
    Colon l    &  35 & $.10_{\pm .03}$ & $.32_{\pm .06}$ & $.38_{\pm .07}$ & $\mathbf{.43}_{\pm .08}$ & $.39_{\pm .07}$ & $.36_{\pm .07}$ \\
    Colon f    &  17 & $.18_{\pm .08}$ & $.26_{\pm .08}$ & $.27_{\pm .09}$ & $.45_{\pm .11}^\ast$ & $\mathbf{.48}_{\pm .08}^\ast$ & $.46_{\pm .10}^\ast$ \\
    Liver l    &  34 & $.13_{\pm .03}$ & $.38_{\pm .11}$ & $.43_{\pm .11}$ & $.47_{\pm .10}^\ast$ & $\mathbf{.48}_{\pm .11}^\ast$ & $.37_{\pm .09}$ \\
    Liver f    &  57 & $.12_{\pm .03}$ & $.22_{\pm .04}$ & $.27_{\pm .04}$ & $\mathbf{.47}_{\pm .06}^\ast$ & $.40_{\pm .05}^\ast$ & $.36_{\pm .05}^\ast$ \\
    \midrule
    Liver l $\to$ CRLM & 218 & $.06_{\pm .01}$ & $.14_{\pm .01}$ & $.18_{\pm .02}$ & $\mathbf{.35}_{\pm .03}^\ast$ & $.31_{\pm .02}^\ast$ & $.30_{\pm .02}^\ast$ \\
    Liver f $\to$ CRLM & 271 & $.07_{\pm .01}$ & $.17_{\pm .02}$ & $.22_{\pm .02}$ & $\mathbf{.26}_{\pm .02}^\ast$ & $\mathbf{.26}_{\pm .02}^\ast$ & $.25_{\pm .02}^\ast$ \\
    \bottomrule
  \end{tabular}
  \caption{\textbf{Uncertainty margins.} IoU between the margin a map leaves between the thresholds $0.25$ and $0.75$ and the margin of the label-derived reference (Sup.~\ref{sec:suppl:operating}) on the lesion models, mean over patches with its case-level bootstrap standard deviation. $^\ast$ marks an image-dependent map significantly above its counterpart with one map per model, isotonic$_f$ against isotonic, beta$_f$ against beta and $\Psi(f_{\mathrm{eff}}, D_{\mathrm{eff}})$ against both. The conditioned maps condition on the per-patch $f$ of Eq.~\eqref{eq:fdfixed}. \textbf{Bold} highlights the best method. The last two rows apply the two liver models unchanged to the external CRLM cohort (Sup.~\ref{sec:suppl:external}); beta, isotonic and their conditioned forms are fitted on the MSD cases and applied unchanged, so CRLM's labels are used only for evaluation.}
  \label{tab:operating:main}
\end{table}

%% file: sec/7_conclusion_and_discussion.tex
\section{Conclusion}

Widely used compound segmentation losses distort predicted probabilities in ways that depend on the individual image, limiting what a shared calibration map can correct. We derive a simple image-specific map that improves calibration without retraining or held-out labels. When labels are plentiful, conditioning the fitted map on the image's own $f$ improves the fit compared to the unconditioned case for most models. Using $\Psi$ and the proposed image-conditioned post hoc calibration methods improves not only raw calibration metrics but also downstream tasks, such as detecting the label-derived $0.25$--$0.75$ posterior probability margin. 

\subsection{Limitations}
Our approach assumes that a network's outputs are at the stationary point of the conditional risk for the image's own $(f,D)$ (Remark~\ref{rem:linear}). This requires the network to infer $f$ and $D$ from its input. Networks that can read a global statistic of their input track it where the posterior is known (Sup.~\ref{sec:suppl:fsweep}). On the real models, whose posterior is unknown, the evidence is indirect. The solved pair is close to the label-measured one (Sup.~Table~\ref{tab:eq13}), and a per-image pair improves on a fixed one (Table~\ref{tab:heldout}). $\Psi$ removes only the miscalibration induced by the loss. The miscalibration from imperfect generalization always requires held-out labels. At small $f$, the map compresses a wide band of outputs into a narrow band of posteriors, so errors in the output or in the estimated $f$ are amplified (Sup.~\ref{sec:criterion}).

\label{sec:limitations}

%% file: sec/X_suppl.tex
\clearpage
\maketitlesupplementary
\FloatBarrier

\input{appendix_sec/00_glossary}
\newpage
\FloatBarrier
\input{appendix_sec/A_derived_map}
\newpage
\FloatBarrier
\input{appendix_sec/11_variants}

\FloatBarrier
\newpage
\input{appendix_sec/14_pooled}

\FloatBarrier
\newpage
\input{appendix_sec/15_fsweep}
\FloatBarrier
\newpage
\input{appendix_sec/25_volfluct}
\FloatBarrier
\newpage
\input{appendix_sec/07_protocol}
\input{appendix_sec/08_roi}

\input{appendix_sec/26_ibts}
\FloatBarrier
\newpage
\input{appendix_sec/24_operating}

\input{appendix_sec/23_budget}
\input{appendix_sec/09_ts}
\FloatBarrier
\newpage
\input{appendix_sec/19_multiclass}

\FloatBarrier
\newpage
\input{appendix_sec/04_proofs}
\FloatBarrier
\newpage
\input{appendix_sec/28_generalization}

\FloatBarrier
\newpage
\input{appendix_sec/29_lossvar}

\FloatBarrier
\newpage
\input{appendix_sec/30_annotators}

\FloatBarrier
\newpage
\input{appendix_sec/31_conditioning}

%% file: appendix_sec/00_glossary.tex
\section*{Notation and terms}
\phantomsection
\label{sec:suppl:glossary}

{\small
\renewcommand{\arraystretch}{1.15}
\noindent\begin{tabular}{@{}>{\raggedright\arraybackslash}p{0.17\linewidth}>{\raggedright\arraybackslash}p{0.55\linewidth}>{\raggedright\arraybackslash}p{0.23\linewidth}@{}}
\toprule
Symbol & Description & Occurrences \\
\midrule
$x$ & The image patch the network sees & Sec.~\ref{sec:links} \\
$Y_i$, $Y$ & The label of voxel $i$, a random variable given $x$; $Y$ the mask & Sec.~\ref{sec:links}, Eq.~\eqref{eq:ab} \\
$\eta_i$ & The posterior probability $\mathbb{P}(Y_i{=}1 \mid x)$ that voxel $i$ is foreground & Sec.~\ref{sec:links}, Eqs.~\eqref{eq:balance}, \eqref{eq:psi} \\
$q_i$ & The network's output at voxel $i$, its foreground probability & Sec.~\ref{sec:links} \\
$\ell_1$, $\ell_0$ & The loss at a voxel whose label is $1$ and $0$, so that $\ell(q, y) = y\,\ell_1(q) + (1-y)\,\ell_0(q)$ & Eq.~\eqref{eq:pulls} \\
$R(q)$ & The conditional risk $\mathbb{E}[L(q,Y) \mid x]$; at one voxel $\eta\,\ell_1(q) + (1-\eta)\,\ell_0(q)$ & Sec.~\ref{sec:links}, Prop.~\ref{prop:link} \\
$q^\ast$ & The output that minimizes the risk $R$ at a voxel with posterior $\eta$ & Prop.~\ref{prop:link}, Eqs.~\eqref{eq:balance}, \eqref{eq:psi}, Sup.~\ref{sec:criterion} \\
$g_1$, $g_0$ & The pull up $-\ell_1'$ and the pull down $\ell_0'$ & Eqs.~\eqref{eq:pulls}--\eqref{eq:psi} \\
$L^{\mathrm{p}}$, $L^{\mathrm{r}}$ & The pointwise term (CE) and the region term (soft Dice) of a compound loss $L = L^{\mathrm{p}} + L^{\mathrm{r}}$ & Sec.~\ref{sec:region} \\
$g_1^{\mathrm{p}}$, $g_0^{\mathrm{p}}$ & The pulls of the pointwise term; $1/q$ and $1/(1-q)$ for CE & Prop.~\ref{prop:exact}, Eq.~\eqref{eq:compound}, Sec.~\ref{sec:cedice} \\
$a$, $b$ & The region pulls, which the region term adds to the pull up and to the pull down; $a + b = 1/f$ & Eqs.~\eqref{eq:ab}, \eqref{eq:compound}, Prop.~\ref{prop:exact} \\
$N$, $P$ & The number of voxels of the patch; the predicted foreground mass $\sum_i q_i$ & Sec.~\ref{sec:region} \\
$S$, $I$ & The mean sums: the expected true foreground mass $\sum_i \eta_i$ and its intersection with the output $\sum_i q_i \eta_i$; $S_Y$ and $I_Y$ against one mask $Y$ & Sec.~\ref{sec:region}, Eqs.~\eqref{eq:ab}, \eqref{eq:compound} \\
$f$, $D$ & The foreground fraction $(P+S)/2N$, the mean of the predicted and the expected true fraction, and the soft Dice $2I/(P+S)$ between the output and the posterior, both of one patch & Eq.~\eqref{eq:compound}; Secs.~\ref{sec:links}--\ref{sec:experiments} \\
$f_Y$, $D_Y$ & The same two quantities measured against one mask $Y$ & Eq.~\eqref{eq:ab} \\
$\Psi$, $\Psi_{f,D}$ & The calibration map $q \mapsto \eta$; its closed form for CE\,$+$\,soft Dice at $(f, D)$ & Eqs.~\eqref{eq:psi}, \eqref{eq:cedicelink} \\
$\tau_{f,D}$ & The output at which $\Psi_{f,D} = \tfrac12$: thresholding $q$ at $\tau_{f,D}$ thresholds the posterior at $\tfrac12$ & Sec.~\ref{sec:map}, Sup.~\ref{sec:suppl:fsweep} \\
$f^\star$, $D^\star$ & The pooled pair of the training patches with foreground, the pair the loss selects for a network that cannot estimate $f$ and $D$ from its input & Eq.~\eqref{eq:fDstar}, Sup.~\ref{sec:suppl:variants}, Table~\ref{tab:heldout} \\
$B$, $f_{\mathrm{avg}}$, $D_{\mathrm{batch}}$ & Under a pooled Dice: the batch size, and the foreground fraction and the Dice of the batch scored as one concatenated image & Sec.~\ref{sec:estimation}, Eq.~\eqref{eq:feff} \\
$f_{\mathrm{eff}}$, $D_{\mathrm{eff}}$ & The patch's own pair blended with its $B-1$ training partners; the patch's own pair when $B = 1$ & Eq.~\eqref{eq:feff}, Tables~\ref{tab:heldout}, \ref{tab:operating:main} \\
$\lambda_0$, $\lambda_1$ & The end slopes of $\Psi$: the limits of $\Psi(q)/q$ as $q \to 0$ and of $(1-\Psi(q))/(1-q)$ as $q \to 1$ & Sec.~\ref{sec:baselines} \\
$h$ & The bandwidth of the kernel in $\log f$ that conditions the fitted maps, $h = 1$ & Sec.~\ref{sec:baselines}, Sup.~\ref{sec:suppl:protocol} \\
$C$ & The number of foreground channels & Sec.~\ref{sec:exp:multiclass}, Sup.~\ref{sec:suppl:multiclass} \\
\bottomrule
\end{tabular}}

\newpage

{\small
\renewcommand{\arraystretch}{1.15}
\noindent\begin{tabular}{@{}>{\raggedright\arraybackslash}p{0.17\linewidth}>{\raggedright\arraybackslash}p{0.55\linewidth}>{\raggedright\arraybackslash}p{0.23\linewidth}@{}}
\toprule
Term & Description & Occurrences \\
\midrule
image & The patch the network sees; $f$, $D$ and the map are computed per image & Sec.~\ref{sec:links} and throughout \\
pull up, pull down & How strongly a gradient step on a voxel labeled $1$ raises $q$ ($g_1$), and on a voxel labeled $0$ lowers $q$ ($g_0$) & Eqs.~\eqref{eq:pulls}, \eqref{eq:balance} \\
balance condition & At the minimal risk, the expected pull up $\eta\,g_1$ equals the expected pull down $(1-\eta)\,g_0$ & Eq.~\eqref{eq:balance}, Prop.~\ref{prop:link} \\
calibration map & The function from the output $q$ to the posterior $\eta$ that the balance condition implies. The inverse link of \citet{reid2010composite} & Eq.~\eqref{eq:psi} \\
pointwise term, region term & A loss in which each voxel's term depends only on its own output and label (CE); a loss of sums over the whole patch, which couples all voxels (soft Dice) & Sec.~\ref{sec:region} \\
region pulls & The pull a region term exerts on a voxel: $a$ the pull up of a voxel labeled $1$, $b$ the pull down of a voxel labeled $0$ & Eqs.~\eqref{eq:ab}, \eqref{eq:compound}, Prop.~\ref{prop:exact} \\
approximation at the mean sums & Eq.~\eqref{eq:compound} evaluates the region pulls at the expected sums $S$ and $I$ instead of averaging them over the masks an image can carry (Prop.~\ref{prop:exact}). This is exact when the mask's volume does not vary given the image & Eq.~\eqref{eq:compound}, Rem.~\ref{rem:linear}, Sup.~\ref{sec:suppl:volfluct} \\
fixed point & The pair $(f, D)$ consistent with the outputs, obtained by replacing the labels in Eq.~\eqref{eq:compound} by $\Psi_{f,D}(q)$, solved per image without labels & Eq.~\eqref{eq:fdfixed} \\
pooled Dice & nnU-Net's \texttt{batch\_dice}: the soft Dice of the $B$ patches of a batch, computed as one concatenated image. Active for the \texttt{3d\_fullres} models & Sec.~\ref{sec:estimation}, Sec.~\ref{sec:exp:setup}, Sup.~\ref{sec:suppl:pooled} \\
label-free & Needs no labels of the data it calibrates. Under a pooled Dice, the blend of Eq.~\eqref{eq:feff} uses statistics of the training patches & Sec.~\ref{sec:estimation}, Tables~\ref{tab:heldout}, \ref{tab:operating:main} \\
fitted map & A map fitted on held-out labels, leave-one-case-out: temperature, Platt, beta, isotonic and their conditioned versions & Sec.~\ref{sec:baselines}, Table~\ref{tab:heldout} \\
one map per model & A map applied unchanged to every image of a model, such as beta, isotonic or $\Psi(f^\star, D^\star)$ & Sec.~\ref{sec:baselines}, Tables~\ref{tab:heldout}, \ref{tab:operating:main} \\
image-dependent map & A map whose parameters change from image to image: $\Psi(f_{\mathrm{eff}}, D_{\mathrm{eff}})$, isotonic$_f$ and beta$_f$ & Sec.~\ref{sec:baselines}, Table~\ref{tab:operating:main} \\
conditioned map & Isotonic$_f$ or beta$_f$: the family fitted for each test image on training voxels weighted by $\exp\!\bigl(-(\log f_k - \log f)^2/2h^2\bigr)$, the proximity of their patch's $f_k$ to the image's $f$ & Sec.~\ref{sec:baselines}, Tables~\ref{tab:heldout}, \ref{tab:operating:main} \\
two sources of miscalibration & The miscalibration induced by the loss, which survives perfect training and $\Psi$ removes without labels, and the miscalibration from imperfect generalization, which only held-out labels can show & Sec.~\ref{sec:exp:residual}, Table~\ref{tab:heldout} \\
case & One scan of a dataset, from which several patches are taken. Fitted maps are fitted leave-one-case-out, and bootstrap intervals resample cases & Sec.~\ref{sec:exp:setup}, Tables~\ref{tab:heldout}, \ref{tab:operating:main} \\
l, f & In model names such as KiTS~l and KiTS~f: nnU-Net's \texttt{3d\_lowres} and \texttt{3d\_fullres} configuration & Sec.~\ref{sec:exp:setup}, Tables~\ref{tab:heldout}, \ref{tab:operating:main} \\
evaluation region & The voxels around the model's predicted foreground on which ECE and NLL are computed & Sec.~\ref{sec:exp:setup}, Sup.~\ref{sec:suppl:roi} \\
margin & The voxels a map places between the thresholds $0.25$ and $0.75$ & Sec.~\ref{sec:exp:operating}, Table~\ref{tab:operating:main}, Figure~\ref{fig:fspan} \\
label-derived posterior & The reference for the margins, estimated per patch from the labels by the label frequencies in bins of $q$ & Sup.~\ref{sec:suppl:operating}, Table~\ref{tab:operating:main}, Figure~\ref{fig:fspan} \\
\bottomrule
\end{tabular}}

%% file: appendix_sec/A_derived_map.tex
\section{Which losses admit a derived map?}
\label{sec:criterion}

\paragraph{Properness, of CE, MSE, and focal loss.}
\label{sec:pointwise-examples}
If $\Psi$ is the identity, the loss is proper, and outputs need no correction. By Eq.~\eqref{eq:psi} this happens exactly when
\begin{equation}
  \frac{g_0(q)}{g_1(q)} = \frac{q}{1-q}
  \qquad\text{for all } q \in (0,1).
  \label{eq:proper}
\end{equation}
This constrains only the ratio of the two pulls and does not restrict their magnitude, which is the distinction the criterion below rests on. Cross-entropy has $g_1 = 1/q$ and $g_0 = 1/(1-q)$, so the ratio is $q/(1-q)$, $\Psi = \mathrm{id}$, and its outputs are already posterior probabilities. Squared error, $\ell_1 = (1-q)^2$, has $g_1 = 2(1-q)$ and $g_0 = 2q$, the same ratio, and is also proper. Focal loss~\citep{lin2017focal} has
\begin{equation}
  g_1(q) = \frac{d_\gamma(q)}{q},
  \qquad
  d_\gamma(q) = (1-q)^\gamma - \gamma(1-q)^{\gamma-1} q \log q ,
  \label{eq:focal}
\end{equation}
whose ratio is not $q/(1-q)$. Substituting Eq.~\eqref{eq:focal} into Eq.~\eqref{eq:psi} reproduces the correction of \citet{charoenphakdee2021focal}.

\paragraph{The criterion.}
The derived map recovers $\eta$ only where the risk of Proposition~\ref{prop:link} has an interior minimizer. We call a loss \emph{recoverable at} $\eta$ when it does, and \emph{fully recoverable} when it does at every $\eta \in (0,1)$. A loss failing the criterion may stay recoverable on part of the range, as MSE\,$+$\,Dice at $f = \tfrac12$ does at half of all posteriors.

\begin{assumption}
\label{ass:mono}
$g_1$ is continuous, positive and non-increasing; $g_0$ is continuous, positive
and non-decreasing; and $g_0/g_1$ is strictly increasing.
\end{assumption}

Every loss considered here satisfies Assumption~\ref{ass:mono}, which makes the \emph{pointwise} risk of Sec.~\ref{sec:region} quasi-convex, so $\Psi$ is strictly monotone and $q^\ast$ is interior exactly on the open interval between the values of Eq.~\eqref{eq:psi} at the two ends of the range.

\begin{proposition}[The edges]
\label{prop:edges}
Under Assumption~\ref{ass:mono}, $q^\ast$ is interior exactly when $\eta_{\mathrm{lo}} < \eta < \eta_{\mathrm{hi}}$, the values of Eq.~\eqref{eq:psi} at the two ends of the range,
\begin{equation}
  \eta_{\mathrm{lo}} = \frac{g_0(0^+)}{g_1(0^+) + g_0(0^+)},
  \qquad
  \eta_{\mathrm{hi}} = \frac{g_0(1^-)}{g_1(1^-) + g_0(1^-)},
  \label{eq:edges}
\end{equation}
where $0^+$ and $1^-$ denote the one-sided limits $q \downarrow 0$ and $q \uparrow 1$: the pulls need not be defined at the endpoints themselves, and CE's are infinite there.
\end{proposition}

The hypothesis of the theorem on the pointwise pulls is Assumption~\ref{ass:mono}, and both results are proved in Sup.~\ref{sec:proofs}.

\begin{theorem}[Recoverability criterion]
\label{thm:criterion}
Let $L = L^{\mathrm{p}} + L^{\mathrm{r}}$ have finite region pulls $a, b > 0$ and continuous,
positive pointwise pulls, $g_1^{\mathrm{p}}$ non-increasing and $g_0^{\mathrm{p}}$ non-decreasing
with a strictly increasing ratio. Then $L$ is fully recoverable if and only if
\begin{equation}
  \lim_{q \to 0^+} g_1^{\mathrm{p}}(q) = \infty
  \qquad\text{and}\qquad
  \lim_{q \to 1^-} g_0^{\mathrm{p}}(q) = \infty .
  \label{eq:criterion}
\end{equation}
\end{theorem}

\begin{figure}[t]
  \centering
  \includegraphics[width=0.72\linewidth]{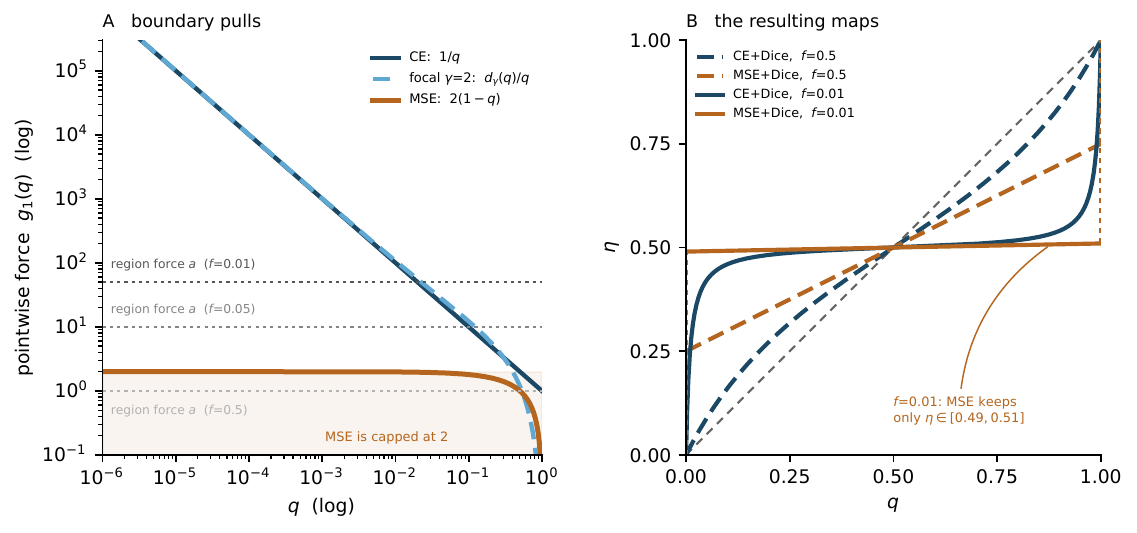}
  \caption{%
    \textbf{Recoverable iff the pointwise pull diverges at the boundary.}
    \textbf{(A)} The pull up against the constant region pull $a$: CE and focal
    exceed any $a$, squared error caps at $2$. \textbf{(B)} The resulting maps:
    MSE\,$+$\,Dice is linear on a window of width $2f/(2f+1)$ and dotted verticals
    mark posteriors it cannot represent. CE+Dice is fully recoverable in comparison.
  }
  \label{fig:criterion}
\end{figure}

By Eq.~\eqref{eq:edges}, a pointwise loss that pulls without bound as $q \to 0$ makes the denominator of $\eta_{\mathrm{lo}}$ diverge, so $\eta_{\mathrm{lo}} = 0$ and no posterior is lost. A bounded pull is eventually exceeded by a constant region pull, the optimum moves to the corner, and a whole range of posteriors produces the same output. Figure~\ref{fig:criterion}(A) contrasts the two cases. CE and focal both have $g_1^{\mathrm{p}} \sim 1/q$, and they pass the criterion combined with Dice, Tversky or Jaccard alike, since a region term changes only the two constants. MSE fails, its pull capping at $2$, so \eqref{eq:edges} and
\eqref{eq:compound} give
\begin{equation}
  \Psi(q) = \frac{2q + b}{2 + a + b},
  \qquad
  \eta \in \Big[\tfrac{b}{2+a+b},\ \tfrac{2+b}{2+a+b}\Big],
  \label{eq:msewindow}
\end{equation}
a window of width $2/(2+a+b) = 2f/(2f+1)$ by \eqref{eq:compound}. The foreground fraction alone sets the width, since $a+b = 1/f$, and therefore determines the size of the magnitude of the constants $a$ and $b$. The window retains $50\%$ of the posterior range at $f = 0.5$, $9\%$ at $f = 0.05$ and $2\%$ at $f = 0.01$ (Figure~\ref{fig:criterion}B), and such a model is a point predictor almost everywhere.

\paragraph{Beyond CE\,$+$\,Dice.}
\label{sec:suppl:beyond}
Replacing the pointwise component with a different pointwise loss, or the region components with a different region component, preserves the same construction. 

\emph{Focal\,$+$\,Dice.} Focal loss has $g_1^{\mathrm{p}} = d_\gamma(q)/q$, where $d_\gamma$ is its modulating factor Eq.~\eqref{eq:focal}. Putting this into Eq.~\eqref{eq:psi} gives the same skeleton as Eq.~\eqref{eq:cedicelink}, with $d_\gamma(q)$ in place of the constant numerator of CE's $1/q$ pull. Since $d_\gamma(0) = 1$ the boundary pull still diverges like $1/q$, so Theorem~\ref{thm:criterion} applies.

\emph{Tversky and Jaccard.} Repeating Eq.~\eqref{eq:ab} for the Tversky loss~\citep{salehi2017tversky}, with $\alpha_{\mathrm{T}}$ weighting false negatives and $\beta_{\mathrm{T}}$ false positives, gives
$a/b = \bigl[1/\mathrm{TI} - (1-\alpha_{\mathrm{T}})\bigr]/\beta_{\mathrm{T}}$, reducing to $(2-D)/D$ at $\alpha_{\mathrm{T}} = \beta_{\mathrm{T}} = \tfrac12$ and to $1/J$ at $\alpha_{\mathrm{T}} = \beta_{\mathrm{T}} = 1$, the soft Jaccard behind Lov\'asz-Softmax~\citep{berman2018lovasz}. Soft Dice and Jaccard both reach $a = b$ at a perfect fit, so their maps fix $\tfrac12$ and a $0.5$ threshold is correct for a converged model, whereas the asymmetric Tversky never does. At $\alpha_{\mathrm{T}} = 0.7$, $\beta_{\mathrm{T}} = 0.3$ the pulls stay in the ratio $7\!:\!3$ even at $\mathrm{TI} = 1$, so trading false negatives against false positives displaces the decision threshold \emph{permanently}, not only while the model is imperfect.

\paragraph{The slope at the midpoint.}
The slope of the map at the midpoint,
\begin{equation}
  \Psi_{f,D}'\!\left(\tfrac12\right) = \frac{4f}{1+4f} ,
  \label{eq:slope}
\end{equation}
is dependent solely on $f$ and not on $D$. The map exists for every $f > 0$, but the slope falls with the object size. This means a wide band of outputs is compressed into a narrow band of posteriors, and inverting it can amplify any error in the output or in $\hat f$. In the limit, the map degenerates to a constant.

\begin{proposition}[Degeneration]
\label{prop:collapse}
For fixed $D$, $\Psi_{f,D}(q) \to D/2$ pointwise on $(0,1)$ as $f \to 0$, and
$\Psi_{f,D}'(\tfrac12) \to 0$. The limit is a constant that is independent of $q$, and hence
not invertible.
\end{proposition}

%% file: appendix_sec/11_variants.tex
\section{Estimating $(f,D)$}
\label{sec:suppl:variants}

This section derives the global pair of Eq.~\eqref{eq:fDstar}, shows that Eq.~\eqref{eq:fdfixed} has exactly one solution, and compares that solution with the pair the held-out labels measure.

\subsection{The global pair $(f^\star, D^\star)$}
A model that cannot estimate $f$ and $D$ from its input emits $q = \Phi(\eta)$ for one fixed map $\Phi$, and Eq.~\eqref{eq:fDstar} is the pair the loss-minimizing $\Phi$ corresponds to. Let $\rho_k(\eta)$ be the density of posterior values in training patch $k$. Since CE is a per-voxel mean, perturbing $\Phi$ at one value $\eta$ affects $N\rho_k(\eta)$ voxels of patch $k$, each receiving $\tfrac1N[-\eta a_k + (1-\eta) b_k]$ from the region pulls. The $N$ cancels, and stationarity reads
\begin{equation}
  \eta\Bigl(\tfrac{1}{\Phi} + \bar a(\eta)\Bigr)
  = (1-\eta)\Bigl(\tfrac{1}{1-\Phi} + \bar b(\eta)\Bigr),
  \qquad
  \bar a(\eta) = \frac{\sum_k \rho_k(\eta)\,a_k}{\sum_k \rho_k(\eta)},
  \label{eq:globalfoc}
\end{equation}
and likewise for $\bar b$. Each patch enters with the number of its voxels at posterior $\eta$, so the weights depend on $\eta$. For $\eta$ near $1$ these voxels are the object's interior, whose number is proportional to $f_k$. This weight cancels the $1/f_k$ in $a_k = (2-D_k)/2f_k$, so as $\eta \to 1$, $\bar a \to (2-\bar D)/2f^\star$, with $f^\star$ the mean patch fraction of Eq.~\eqref{eq:fDstar} and $\bar D$ the mean patch Dice. Under a pooled Dice every $a_k$ coincides and Eq.~\eqref{eq:fDstar} is exact. Under a per-sample Dice, Eq.~\eqref{eq:fDstar} keeps $f^\star$ and takes the pooled Dice $D^\star$ in place of $\bar D$, which direct minimization supports (below). Patches without foreground are excluded from $K$: with $S_k = 0$ the soft
Dice is zero for any output, so they exert no region pulls.

Minimizing the loss directly over synthetic patch distributions with median Dice $0.47$ to $0.83$ places the optimal $D$ within $0.01$ of $D^\star$, and under a pooled Dice reproduces $f^\star$ and $D^\star$ to four digits. Weighting every patch equally instead, $1/\mathbb{E}[1/f]$ and $\mathbb{E}[D/f]/\mathbb{E}[1/f]$, lets near-empty patches dominate. It places $D$ $0.06$--$0.22$ too low, and on spleen \texttt{3d\_fullres} it returns $D = 0.64$ for a network whose median patch Dice is $0.98$. Under a per-sample Dice no single $\Psi_{f,D}$ is exactly optimal, since the $a_k$ differ between patches, but the best one changes ECE against Eq.~\eqref{eq:fDstar} only in the fourth decimal on every model.

\subsection{The per-image pair $(\hat f, \hat D)$}
Since $\partial\Psi/\partial f \propto q - D/2$ changes sign, the right-hand side of
Eq.~\eqref{eq:fdfixed} is not monotone in $f$, but the solution is still unique.
\begin{proposition}[One root]
\label{prop:oneroot}
For any outputs $q_i \in (0,1)$, the system \eqref{eq:fdfixed} has exactly one solution with
$f > 0$ and $D > 0$, and it has $\bar q/2 \le f \le (\bar q + 1)/2$ and $D \le 1$.
\end{proposition}
Read as curves $D(f)$ in the $(f,D)$ plane, the first equation is strictly increasing wherever it
is positive and the second strictly decreasing, so they cross once (\S\ref{sec:proofs}). A solve
that converges with $D > 0$ therefore returns the same pair from any starting point. The second
crossing, at $f < \bar q/2$, has $D < 0$ and a negative $\Psi$.

\paragraph{The solved pair against held-out labels.}
\label{sec:suppl:eq13check}
A unique solution need not be the right one: Eq.~\eqref{eq:fdfixed} puts the map's own output
where the labels should be. Its two equations are identities that held-out labels can check,
$\sum_i \Psi(q_i) = S_Y$ and $\sum_i q_i\Psi(q_i) = I_Y$, that is, $\hat f = f_Y$ and
$\hat D = D_Y$ for the pair the labels measure. Table~\ref{tab:eq13} compares them per whole
validation patch on the $746$ patches of Table~\ref{tab:heldout} that contain label foreground.
The median $\hat f / f_Y$ is within $2\%$ of one on six models and between $0.94$ and $0.96$ on
three; on colon \texttt{3d\_lowres} it is $0.85$, where the model's own soft volume is $0.80$ of
the label volume. $\log\hat f$ tracks $\log f_Y$ at $r = 0.90$--$1.00$. The median $\hat D$ is
within $0.06$ of $D_Y$ on all models but colon \texttt{3d\_lowres} ($0.09$), closer on every model
than the soft Dice of the output with itself, which overestimates $D_Y$ by $0.02$ to $0.21$, but it
correlates with $D_Y$ only at $0.38$--$0.98$. $D$ is identified weakly because its coefficient
$\partial\Psi/\partial D = q(1-q)/2[f+q(1-q)]$ vanishes as $q \to 0$ or $q \to 1$: $\hat D$ is
least certain where the map depends on it least. On spleen and pancreas \texttt{3d\_fullres}, where the
constant $D^\star$ calibrates better than $\hat D$ (Table~\ref{tab:heldout}), replacing $\hat D$ by $D_Y$
(blended as in Eq.~\eqref{eq:feff}) does not close the gap (spleen: ECE/NLL $0.046/0.193$ against
$0.047/0.194$, and $0.035/0.172$ with $D^\star$), so the gap does not come from estimating $D$.

\paragraph{Sensitivity.} On the patches of Table~\ref{tab:heldout}, changing $f$ by $10\%$ changes
the NLL of $\Psi(f_{\mathrm{eff}}, D_{\mathrm{eff}})$ by at most $0.017$, and changing $D$ by $0.05$ by at most
$0.013$. Solving the pair from logits with Gaussian noise of standard deviation $0.5$ moves it by at
most $0.4\%$ in $f$ and $0.003$ in $D$ (median over patches) and changes the NLL by at most $0.001$.
Solving it from underconfident or overconfident outputs, with the logits scaled by $0.8$ or $1.25$,
raises the NLL by at most $0.049$ and $0.001$.

\input{tables/tab_eq13_moments}

%% file: tables/tab_eq13_moments.tex
\begin{table}[!ht]
  \centering\small
  \setlength{\tabcolsep}{4pt}
  \resizebox{\textwidth}{!}{%
  \begin{tabular}{lcccccccccc}
    \toprule
    & Panc. l & Panc. f & Spleen l & Spleen f & KiTS l & KiTS f & Colon l & Colon f & Liver l & Liver f \\
    \midrule
    patches & 240 & 92 & 27 & 23 & 120 & 101 & 35 & 14 & 44 & 50 \\
    \addlinespace
    median $\hat f / f_Y$ & 0.98 & 1.00 & 0.99 & 0.99 & 1.00 & 1.00 & 0.85 & 0.94 & 0.96 & 0.94 \\
    $r(\log \hat f, \log f_Y)$ & 0.97 & 0.97 & 1.00 & 0.99 & 0.99 & 0.90 & 0.94 & 0.97 & 0.95 & 0.99 \\
    \addlinespace
    median $\hat D - D_Y$ & +.043 & +.042 & -.002 & +.003 & -.016 & +.014 & +.091 & +.058 & +.054 & +.028 \\
    median $D_{qq} - D_Y$ & +.115 & +.112 & +.021 & +.018 & +.088 & +.065 & +.211 & +.131 & +.155 & +.124 \\
    $r(\hat D, D_Y)$ & 0.38 & 0.63 & 0.97 & 0.93 & 0.70 & 0.79 & 0.70 & 0.98 & 0.70 & 0.54 \\
    \bottomrule
  \end{tabular}%
  }
  \caption{The pair solved from the output by \eqref{eq:fdfixed} against the pair the held-out labels measure, $f_Y = (P + S_Y)/2N$ and $D_Y = 2I_Y/(P + S_Y)$, per whole validation patch, over the patches Table~\ref{tab:heldout} scores that contain label foreground. The estimator never sees $S_Y$ or $I_Y$. $D_{qq} = \sum_i q_i^2 / \sum_i q_i$ is the soft Dice of the output against itself, the label-free guess at $D$ that uses no map.}
  \label{tab:eq13}
\end{table}

%% file: appendix_sec/14_pooled.tex
\section{The pooled-Dice effective pair}
\label{sec:suppl:pooled}

Under \texttt{batch\_dice=True}, the effective pair of Eq.~\eqref{eq:feff} replaces the image's own pair (Section~\ref{sec:estimation}). This section derives the effective pair, verifies it on networks trained at different batch sizes, and compares the two-step estimator of the tables with the coupled one.

\paragraph{Derivation.}
Under a pooled Dice a batch of $B$ patches is one concatenated image with $P + S = 2N\sum_k f_k$, so the region pulls on a voxel scale as $1/\sum_k f_k$. CE is a mean over all $BN$ voxels of the batch and carries a factor of $1/(BN)$ per voxel. The stationarity of CE\,$+$\,Dice at a voxel with posterior $\eta$ then reads
\begin{equation}
  (q-\eta) \;=\; \frac{BN\cdot 2}{2N\sum_k f_k}\,\bigl(\eta - \tfrac{D}{2}\bigr)\,q(1-q)
           \;=\; \frac{1}{f_{\mathrm{avg}}}\,\bigl(\eta - \tfrac{D}{2}\bigr)\,q(1-q),
  \label{eq:pooled_balance}
\end{equation}
The displacement is that of a single image of fraction $f_{\mathrm{avg}}$. Under \texttt{batch\_dice=False} the Dice is a per-sample mean whose own $1/B$ cancels
that of cross-entropy, leaving $f_k$ per image. The split of the pooled pull between the two branches is set by $D_{\mathrm{batch}}$ at the same weight $1/(P+S) \propto 1/f_{\mathrm{avg}}$. Averaging both over the partners the sampler pools with gives Eq.~\eqref{eq:feff}. Since $1/f_{\mathrm{avg}}$ is convex, $f_{\mathrm{eff}}$ lies between the harmonic mean of the patch fractions, which it approaches at small $B$, and their arithmetic mean, which it approaches as $B$ grows.

\begin{figure}[!ht]
  \centering
  \includegraphics[width=\linewidth]{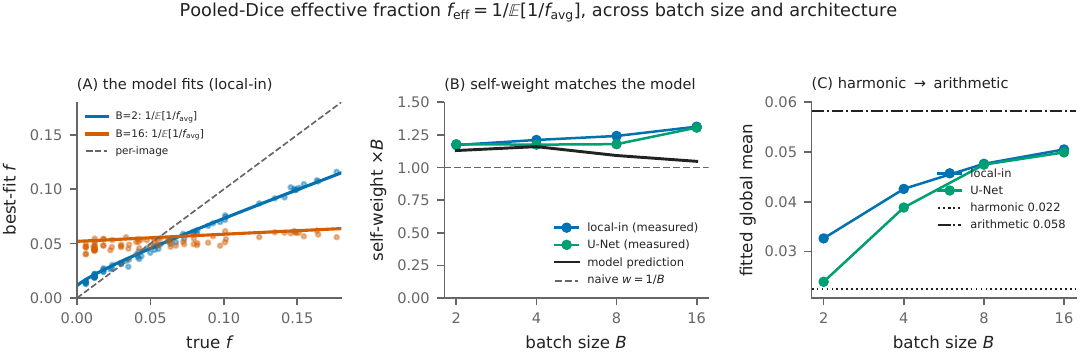}
  \caption{%
    \textbf{The pooled-Dice effective fraction.}
    \textbf{(A)} $f_{\mathrm{eff}}$ of Eq.~\eqref{eq:feff} (curves) against the fraction each
    trained network converged to (points), at $B = 2$ and $B = 16$.
    \textbf{(B)} The measured weight of the image's own $f$ times $B$ (points) against the
    prediction of Eq.~\eqref{eq:feff} (line), for both networks.
    \textbf{(C)} The fitted global fraction moves from the harmonic mean at $B = 2$ toward the
    arithmetic mean as $B$ grows.%
  }
  \label{fig:pooled}
\end{figure}

\paragraph{Verification.}
We train one network per architecture and batch size on a mixture spanning a $29\times$ range of $f$, with the range varying with object count. Varying by object count makes the local evidence at a boundary independent of $f$. Then we recover the effective fraction each network converged to as the $(f,D)$ at which $\Psi$ reproduces the true posterior (Figure~\ref{fig:pooled}). Eq.~\eqref{eq:feff} tracks it with an
RMSE of about $0.005$ at every batch size, against $0.006$--$0.031$ for the harmonic and $0.008$--$0.015$ for the arithmetic mean. The fitted weight of the image's own $f$ scales as $1/B$, with $wB \approx 1.2$ against the $1.1$ that Eq.~\eqref{eq:feff} predicts. Both results hold for a $31$k-parameter network that reads $f$ only through its normalization statistics and for a $1.4$M-parameter U-Net.

\paragraph{The coupled solve.}
The tables solve Eq.~\eqref{eq:fdfixed} with $\Psi_{f,D}$ and blend the result once by Eq.~\eqref{eq:feff}. The coupled estimator instead lets $\Psi_{f_{\mathrm{eff}},D_{\mathrm{eff}}}$ stand in for the image's labels in Eq.~\eqref{eq:fdfixed}, with $(f_{\mathrm{eff}},D_{\mathrm{eff}})$ computed from those moments and the training partners by Eq.~\eqref{eq:feff}. Starting with the two-step solution, a root-finder converges on all $313$ evaluation patches across the five pooled models. The coupled solution moves $f_{\mathrm{eff}}$ by a median of under $2\%$ and $D_{\mathrm{eff}}$ down by $0.01$--$0.04$.

%% file: appendix_sec/15_fsweep.tex
\section{Synthetic experiments with a known posterior}
\label{sec:suppl:fsweep}

Across the ten trained models, $f$ moves together with anatomy, resolution and voxel size, so they cannot show that $f$ causes the displacement. Three manipulations with a known posterior each vary one quantity: $f$ across networks (\S\ref{sec:suppl:sweep:perf}), $f$ within one network
(\S\ref{sec:suppl:mechanism}), and $D$ within one network (\S\ref{sec:suppl:Dsweep}).

\paragraph{The construction.}
The posterior is known because the uncertainty is placed in the labels rather than the input. The input is a deterministic, noiseless transform of the distance $d(v)$ to an object's centre, the posterior is $\eta(v) = \sigma(\kappa(R - d(v)))$, and each label is an independent draw $y(v) \sim \mathrm{Bernoulli}(\eta(v))$. A network trained with CE alone would therefore converge to $\eta$, and any systematic departure of a CE\,$+$\,Dice model from $\eta$ is due to the region term. The loss is nnU-Net's \texttt{DC\_and\_CE\_loss} with \texttt{do\_bg=False}. At fixed boundary softness $\kappa$ a smaller object has more boundary per unit volume, so the attained Dice falls from $0.902$ at $f = 0.5$ to $0.667$ at $f = 0.005$. Every prediction is stated against the $(f, D)$ measured per image.

\subsection{One network per $f$}
\label{sec:suppl:sweep:perf}

\begin{figure}[h]
  \centering
  \includegraphics[width=0.8\linewidth]{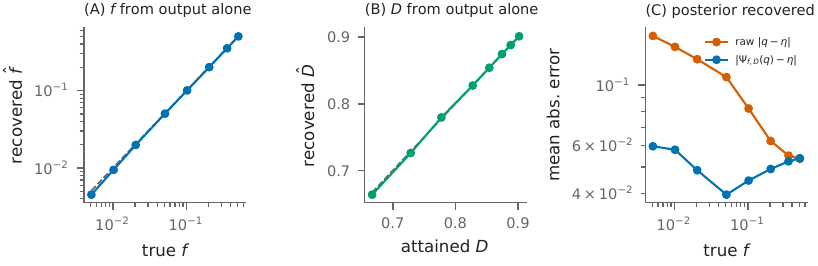}
  \caption{%
    \textbf{One network per $f$.} \textbf{(A, B)} The label-free $(\hat f, \hat D)$ against the
    truth. \textbf{(C)} Posterior error of the raw and the corrected output.%
  }
  \label{fig:fsweep}
\end{figure}

We train one network per foreground fraction, eight values from $0.005$ to $0.5$, with four seeds each and eight held-out volumes per run (Figure~\ref{fig:fsweep}).
\emph{(i) Recovery of $f$ and $D$.} Averaged over the $32$ volumes of each $f$, the label-free estimates of Eq.~\eqref{eq:fdfixed} track the truth at $r = 1.00000$ for $f$ and $r = 0.99989$ for $D$, with the mean $\hat D$ never off by more than $0.0033$. The one sizeable departure is $\hat f$, $11.3\%$ low at $f = 0.005$ and $7.2\%$ at $f = 0.01$ against at most
$2.8\%$ for every $f \ge 0.02$, the $f \to 0$ regime of Prop.~\ref{prop:collapse}.
\emph{(ii) Recovery of the posterior.} $|\Psi_{f,D}(q) - \eta|$ is $2.4$ to $2.7\times$ smaller
than $|q - \eta|$ for every $f \le 0.05$, and the gain decays with $f$, to $1.84\times$ at
$f = 0.1$, $1.27\times$ at $0.2$ and $1.00\times$ at $f = 0.5$.
\emph{(iii) The decision threshold.} The output
at which the posterior crosses $\tfrac12$ correlates with the predicted threshold $\tau_{f,D}$ of Sec.~\ref{sec:map} at
$r = 0.97$ but lies below it by $0.097$ on average, at every $f$, with the largest gap in the middle
of the range.

\subsection{One network across many $f$}
\label{sec:suppl:mechanism}

One network is trained with a per-sample Dice on a mixture whose foreground fraction varies over $27\times$, from $0.0060$ to $0.1642$. The fraction is varied by object \emph{count}, so the local evidence at any boundary is the same whatever the image's $f$, and only a network with access to a global property of the image can condition on it. We compare three networks: a U-Net ($1.40$M parameters) with a global receptive field; a two-layer $3^3$ convolution stack with instance normalization ($31$k), which sees a $5^3$ neighbourhood but divides every voxel by a statistic of the whole volume; and a wider copy of the stack without normalization ($67$k) as the local control.

\begin{figure}[t]
  \centering
  \includegraphics[width=\linewidth]{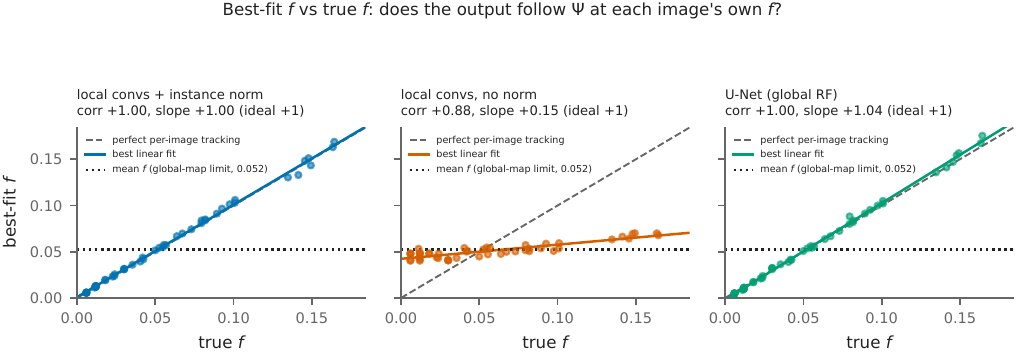}
  \caption{%
    \textbf{One network across many $f$.} Best-fit $f$ against each held-out image's true $f$,
    for one network per architecture trained on the $27\times$ mixture. Dotted line: the mean $f$
    a single global map converges to.%
  }
  \label{fig:mechanism}
\end{figure}

For each held-out image we fit the $(f,D)$ at which $\Psi$ best reproduces the true posterior and plot it against the image's true $f$ (Figure~\ref{fig:mechanism}). The normalized network and the U-Net follow the diagonal ($r = 0.999$, slopes $1.00$ and $1.04$). The best-fit $f$ of the network without normalization rises with a slope of only $0.15$ around a mean of $0.051$, the training mean being $0.052$. Against one global pair, a per-image $(f,D)$ cuts the posterior error from $0.0544$ to $0.0059$ for the normalized network ($9.3\times$) and from $0.0604$ to $0.0168$ for the U-Net ($3.6\times$), but raises it from $0.0170$ to $0.0580$ for the control ($3.4\times$ worse). The estimator reads each image's $f$ correctly on all three networks, the control included ($r \ge 0.9998$). The per-image link, therefore, requires access to a global statistic, which instance normalization supplies, and a U-Net has through its bottleneck. 

\subsection{One network across many $D$}
\label{sec:suppl:Dsweep}

\begin{figure}[t]
  \centering
  \includegraphics[width=\linewidth]{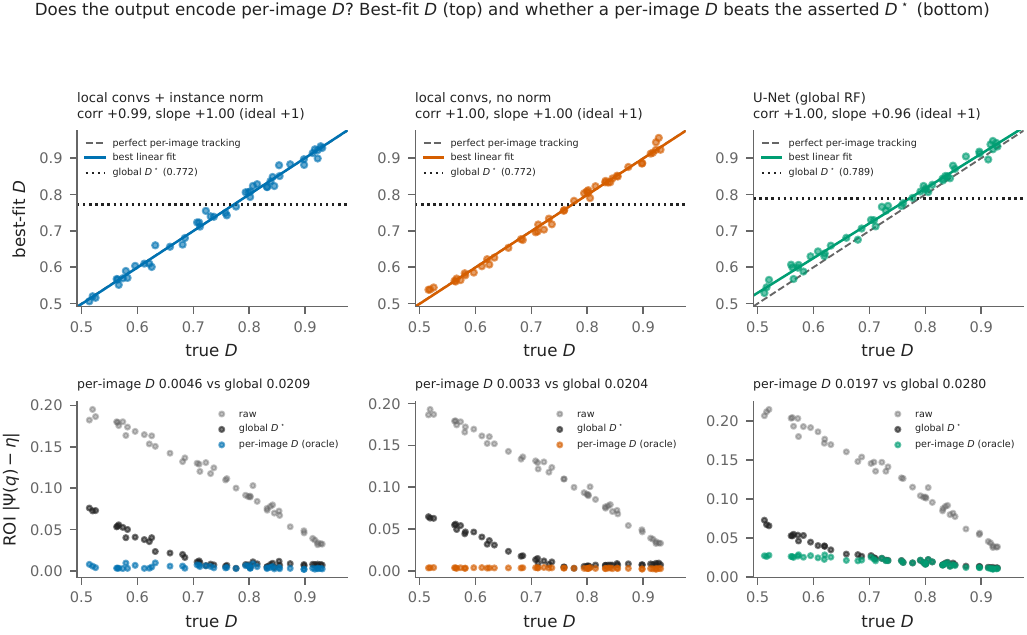}
  \caption{%
    \textbf{One network across many $D$.} One network per column, trained with the foreground
    fraction held at $0.047 \pm 0.003$ while the boundary softness varies. \textbf{Top:} best-fit
    $D$ against the image's true $D$; dotted line: the single global $D^\star$. \textbf{Bottom:}
    posterior error against true $D$ for the raw output and the output corrected with $D^\star$
    and with a per-image $D$.%
  }
  \label{fig:Dmixed}
\end{figure}

To isolate $D$, the object count is adjusted per image to hold the foreground fraction at $0.047 \pm 0.003$, while the boundary softness varies over $\kappa \in [0.61, 5.85]$, so the attained Dice ranges from $0.51$ to $0.93$. The best-fit $D$ follows the diagonal for all three networks (Figure~\ref{fig:Dmixed}; $r = 0.995$ to $0.997$, slopes $0.96$ to $1.01$), the label-free estimate recovers it ($r \geq 0.999$), and a per-image $D$ instead of one global $D$ cuts the posterior error by $1.4\times$ for the U-Net, $4.2\times$ for the normalized and $5.3\times$ for the local network, within $1$ to $18\%$ of an oracle per-image $D$. 
\paragraph{Scope.}
The three manipulations show that $f$ governs the displacement, that a single network realizes it per image whenever it can read a global statistic, and that $D$ is recoverable per image. They do not establish external validity, since the objects are spheres and the only irreducible uncertainty is label noise; the trained models of Sec.~\ref{sec:experiments} cover real anatomy.

%% file: appendix_sec/25_volfluct.tex
\section{When the mask's volume fluctuates}
\label{sec:suppl:volfluct}

Eq.~\eqref{eq:compound} evaluates the region pulls $a(Y)$ and $b(Y)$ at the mean sums
$\bar S = \mathbb{E}[S_Y \mid x]$ and $\bar I = \mathbb{E}[I_Y \mid x]$, whereas
Proposition~\ref{prop:exact} makes them conditional means over the masks an image can carry. This
section derives the difference to first order and measures the error of the map under a coherent
fluctuation, against a known posterior.

\paragraph{The first-order departure.}
The plug-in is exact when $S_Y$ and $I_Y$ do not vary given $x$, and when the Dice is computed
against $\eta$ in place of $Y$. Otherwise, expanding $a(Y)$ and $b(Y)$ to first order about
$(\bar S, \bar I)$ and conditioning on $Y_j$, with
$\mathbb{E}[S_Y - \bar S \mid Y_j = 1] = \mathrm{Cov}(S_Y, Y_j)/\eta_j$,
$\mathbb{E}[S_Y - \bar S \mid Y_j = 0] = -\mathrm{Cov}(S_Y, Y_j)/(1-\eta_j)$ and likewise for
$I_Y$, gives
\begin{equation}
\begin{aligned}
  \frac{a_j}{a} - 1 &= -\frac{(1-D)\,\mathrm{Cov}(S_Y, Y_j) + \mathrm{Cov}(I_Y, Y_j)}
                             {\eta_j\,(P+\bar S)\,(1 - D/2)},
  \\[2pt]
  \frac{b_j}{b} - 1 &= \frac{D\,\mathrm{Cov}(S_Y, Y_j) - \mathrm{Cov}(I_Y, Y_j)}
                           {(1-\eta_j)\,(P+\bar S)\,D/2}.
\end{aligned}
  \label{eq:firstorder}
\end{equation}
Under conditionally independent labels $\mathrm{Cov}(S_Y, Y_j) = \eta_j(1-\eta_j)$ and
$\mathrm{Cov}(I_Y, Y_j) = q_j\,\eta_j(1-\eta_j)$, so both departures are $O(1/(P+\bar S))$, and so
are the second-order terms, since $\mathrm{Var}(S_Y \mid x) \le \bar S$. Under a coherent shift of
the contour both covariances are of order $\rho\,\bar S$ for a voxel on the contour, and the
departure is first order in the relative spread $\rho = \mathrm{sd}(S_Y)/\bar S$.

\paragraph{Construction.}
One sphere of radius $R$ in a $48^3$ volume, with the input a noiseless transform of the signed
distance $R - d$ to its surface, so that each volume's boundary is visible to the network. The label thresholds a latent field,
$Y_i = \mathbf{1}\{R - d_i + \delta + \epsilon_i > 0\}$, with $\delta \sim \mathcal{N}(0,\sigma_\delta^2)$
drawn once per mask and $\epsilon_i \sim \mathcal{N}(0,\sigma_\epsilon^2)$ per voxel. The posterior
is $\eta_i = \Phi((R - d_i)/\sigma)$ with $\sigma^2 = \sigma_\delta^2 + \sigma_\epsilon^2$ for any split, so
moving the coherent share $\lambda = \sigma_\delta^2/\sigma^2$ from $0$ to $1$ at fixed $\sigma$ leaves $\eta$ unchanged and only changes how the mask's volume fluctuates,
from independent voxels to a rigid shift of the contour. The relative spread
$\rho$ reaches $0.48$ on the smallest object at a contour width of
$\sigma = 1$ voxel and $0.77$ at $\sigma = 1.6$.

\paragraph{Arms.}
The stationary point is approached by a network trained with CE and per-sample soft Dice
on a fresh mask at every step, and reached, for one held-out volume per setting, by one free logit per voxel, optimized directly and therefore at the stationary point of the conditional risk by
construction. Against $\eta$ on the evaluation region we score the raw output, $\Psi_{f,D}$ at the
label-free pair of Eq.~\eqref{eq:fdfixed} and at the plug-in pair of Eq.~\eqref{eq:compound}, and,
as references, the best pull pair $(a,b)$ fitted to $\eta$ and the exact link of
Proposition~\ref{prop:exact}, its pulls estimated by Monte Carlo over $4{,}096$ masks.

\begin{figure}[!ht]
  \centering
  \includegraphics[width=\linewidth]{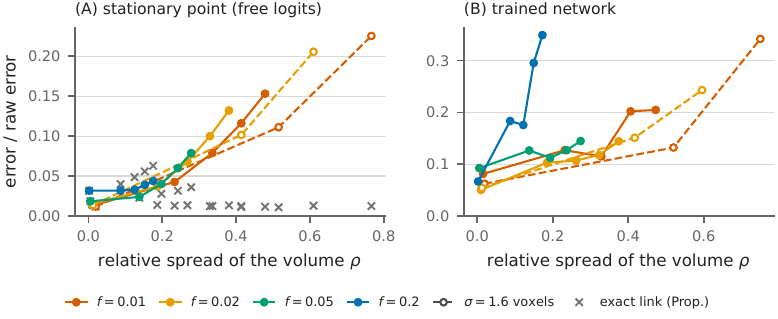}
  \caption{%
    \textbf{The map under a mask whose volume fluctuates.} Error of $\Psi_{f,D}$ at the label-free
    pair as a fraction of the raw output's error, against the relative spread $\rho$ of the
    volume, one colour per object size $f$; along each line the coherent share $\lambda$ rises
    from $0$ to $1$. \textbf{(A)} The free-logit stationary point, with the
    exact link of Proposition~\ref{prop:exact} as a reference. \textbf{(B)} The trained network,
    mean over two seeds and eight held-out volumes. Open markers: contour width $\sigma = 1.6$
    instead of $1$ voxel.%
  }
  \label{fig:volfluct}
\end{figure}

\paragraph{Results.}
At the stationary point (Figure~\ref{fig:volfluct}A), with independent labels the plug-in map reduces the error from $0.04$--$0.18$ to
$0.001$--$0.002$, the same as the exact link, so it is exact up to the optimization noise. Its error grows
with $\rho$, to $0.020$ at $\rho = 0.48$ and $0.045$ at $\rho = 0.77$, while the exact link stays
at $0.001$--$0.003$, so the whole departure is the plug-in's. The plug-in still removes $85$ to
$89\%$ of the raw error at $\rho \approx 0.5$ and $77\%$ at $\rho = 0.77$. The pull up $a$
falls and the pull down $b$ rises by nearly equal fractions, $0.12$ each at $\rho = 0.48$ (Eq.~\eqref{eq:firstorder} gives $0.15$ and $0.13$), so a coherent fluctuation changes the
split of the pull but not its total: it acts like an effective Dice above the attained one and
leaves $f$ intact, and $\Psi$ depends on $D$ only weakly.

On the trained network (Figure~\ref{fig:volfluct}B), the error after the plug-in map is
$0.002$--$0.011$ at $\rho \approx 0$, as for a network trained against the marginal $\eta$ as a
soft target, for which the plug-in is exact. It rises with $\rho$ somewhat faster than at the
stationary point, most on the largest object ($0.0135$ against $0.0018$ at $f = 0.2$ and
$\rho = 0.17$), and at $\sigma = 1$ the exact link does not remove it ($0.0145$ at this point), so there the rise is
the network's remaining distance from the stationary point. A network trained for $400$ instead of $1{,}600$ epochs has $1.3$ to $3.5$ times the error at
$\sigma = 1$, so this distance shrinks with training.

%% file: appendix_sec/07_protocol.tex
\section{Protocol and baselines}
\label{sec:suppl:protocol}

\paragraph{Tasks and training.} The map of Sec.~\ref{sec:cedice} is derived for a single foreground channel, so each dataset is reduced to one binary task before training. Spleen (MSD Task09) and colon (MSD Task10) are binary as published. Pancreas (MSD Task07) includes an organ and a tumor label, which are merged into a single foreground class. KiTS23 ships kidney, tumor, and cyst, and liver (MSD Task03) ships liver and tumor. For these two datasets, only the tumor label is retained, resulting in small objects and a wide range of $f$. \S\ref{sec:suppl:multiclass} treats the native multi-class versions. Every model is nnU-Net~v2 on fold~0 with the planner's configuration and default recipe, without early stopping and with inference from the final checkpoint. Of the two budgets run, $1000$ and $2000$ epochs, the one with the better final EMA pseudo-Dice is reported: $2000$ epochs for KiTS23 and liver, $1000$ for spleen, pancreas, and colon.

\paragraph{Deep supervision.} nnU-Net's default trainer adds the loss at five decoder resolutions, $L = \sum_s w_s L_s(p^{(s)}, y^{(s)})$, on separate output tensors. The full-resolution output $p^{(0)}_j$ enters $L_0$ alone, so $\partial L / \partial p^{(0)}_j = w_0\,\partial L_0 / \partial p^{(0)}_j$, and the positive constant $w_0$ divides out of Eq.~\eqref{eq:balance} as the $1/N$ does. The map is therefore set by the output head's own $(f,D)$, which is the head nnU-Net returns at inference.

\paragraph{Patches and scoring.} Since the loss operates on patches, we evaluate the map at the patch scale. Each validation volume is tiled into non-overlapping patches, $(f,D)$ is solved from each whole patch by Eq.~\eqref{eq:fdfixed}, and metrics are computed on the central half of each tile, within the evaluation region $\mathrm{dilate}(\{q > \tfrac12\},\,r{=}3)$ (\S\ref{sec:suppl:roi}). A patch is scored if the model predicts at least $20$ voxels above $\tfrac12$ and the ROI contains at least $20$. Both rules depend on the output, not on the labels, so every row of Table~\ref{tab:heldout} is scored on the same voxels.

\paragraph{Table~\ref{tab:heldout}.} $\Psi(f^{\star}, D^{\star})$ is one map per model, at the pair of Eq.~\eqref{eq:fDstar}. $\Psi(f_{\mathrm{eff}}, \cdot)$ uses the per image solved $f$, blended by Eq.~\eqref{eq:feff} where the Dice is pooled, and $D^\star$ or $D_{\mathrm{eff}}$. A subscript $f$ marks the image-conditioned fit of Sec.~\ref{sec:baselines}, with the bandwidth $h = 1$ fixed for every model rather than a tuned bandwidth. A star marks $p<.01$ for the comparison the bold asserts, against the same partner on the same cases: an exact sign-flip permutation on the per-case differences for NLL, and a paired bootstrap over cases for ECE, which is a pooled statistic rather than a per-case mean. The first two blocks carry no stars, since their mark is the winner of a multi-way comparison. Of the four rows below the methods, the hard Dice is that of $\{q > \tfrac12\}$ within each case over the evaluation regions of its scored patches, averaged over the cases with label foreground there, $\mathrm{sd}\log f$ is taken over the patches nnU-Net's sampler draws (Table~\ref{tab:fspread}), and the last two rows count the cases on which the label-free map lowers ECE and NLL against the raw output. There, ECE is the debiased squared calibration error of each case at the table's $15$ bins~\citep{kumar2019verified}, $\sum_b (n_b/n)\,[(a_b - c_b)^2 - a_b(1-a_b)/(n_b-1)]$ with $n_b$ voxels, mean output $c_b$ and observed frequency $a_b$ in bin $b$, since the plain per-case ECE is biased upward at the few hundred voxels of a lesion case.

\input{tables/tab_fspread_fp}

\paragraph{Baselines.} The fitted baselines of Table~\ref{tab:heldout} are fitted leave-one-case-out on the evaluation labels. The comparison is not information-matched: the derived map uses no labels. With enough labels, a fitted map should win, \S\ref{app:budget} measures how many labels are needed.

%% file: tables/tab_fspread_fp.tex
\begin{table}[!ht]
  \centering\small
  \setlength{\tabcolsep}{3pt}
  \resizebox{\textwidth}{!}{%
  \begin{tabular}{lrrrrrrrrrr}
    \toprule
    measure & Spleen l & Spleen f & Pancreas l & Pancreas f & Colon f & Colon l & KiTS f & KiTS l & Liver l & Liver f \\
    \midrule
    \multicolumn{11}{l}{\emph{over the patches nnU-Net's sampler draws --- what the loss met}} \\
    $n$ & 264 & 228 & 363 & 268 & 439 & 538 & 434 & 564 & 519 & 430 \\
    sd $\log f$ & 0.442 & 0.452 & 0.479 & 0.509 & 1.027 & 1.099 & 1.556 & 1.759 & 2.023 & 2.158 \\
    \addlinespace
    \multicolumn{11}{l}{\emph{over the evaluation patches --- what the tables are scored on}} \\
    $n$ & 20 & 20 & 190 & 61 & 10 & 24 & 85 & 93 & 22 & 42 \\
    $p_{90}/p_{10}$ & 4.5$\times$ & 3.5$\times$ & 3.1$\times$ & 3.4$\times$ & 3.6$\times$ & 15.7$\times$ & 34.4$\times$ & 111.3$\times$ & 35.4$\times$ & 20.5$\times$ \\
    \bottomrule
  \end{tabular}%
  }
  \caption{How much the per-patch foreground fraction varies within each model. Upper block: the patches nnU-Net's sampler draws in training, the pool the loss met; Table~\ref{tab:heldout} quotes its sd $\log f$, and columns are ordered by it. Lower block: the evaluation patches, restricted for this measurement to those with at least $200$ true foreground voxels, and the ratio of the 90th to the 10th percentile of their $f$.}
  \label{tab:fspread}
\end{table}

%% file: appendix_sec/08_roi.tex
\subsection{The evaluation region}
\label{sec:suppl:roi}

We use $\mathrm{dilate}(\{q>\tfrac12\},\,r{=}3)$, selected from the model's output as the evaluation region for the calibration metrics.

\paragraph{Why evaluation is not done on all voxels.}
The foreground occupies a small fraction of the scans, and calibration metrics are averaged over voxels. Scored over the whole volume, the abundant background voxels decide the number. A model can be arbitrarily wrong wherever the decision is actually difficult and still post an excellent ECE, because the confidently empty voxels that dominate the average are dominating the results. Restricting to a region around the model's predicted foreground removes that irrelevant background mass. The region is a function of the output alone, so it conditions on the model but not on the labels.

%% file: appendix_sec/26_ibts.tex
\subsection{Image-based temperature scaling as a baseline}
\label{sec:suppl:ibts}

\citet{ding2021local} predict a temperature per image (IBTS) with a network that reads the logit map and the image and is trained by NLL on a held-out split.

\paragraph{Protocol.} The regressor takes the foreground logit map and the preprocessed image of a validation patch, average-pools by two, passes four stride-two convolution blocks of $16$, $32$, $64$ and $64$ channels with instance normalization, global-average-pools, and maps through a two-layer head to $\log T$, zero-initialized so that training starts at the raw output. It is trained using the NLL of $\sigma(z/T)$ over the evaluation region of each patch, with random flips and Adam at $10^{-3}$ under a cosine schedule, and the checkpoint is chosen from a fifth of the training cases held back. Like all the other fitted rows of Table~\ref{tab:heldout}, it is trained in leave-one-case-out style on the fold-0 validation cases, one network per held-out case. It is run only on the four models with enough cases in the validation split ($46$ to $85$ cases). We train IBTS on the evaluation region rather than on every voxel of the patch. Trained on every voxel (as in Ding et al.), it is worse than a global temperature on all four models.

\paragraph{Details on the results.} Its predicted temperatures do not track the per-patch optimum defined by the patch's own labels: over held-out patches, the correlation of the two $\log T$ is $-0.03$, $-0.27$, $+0.10$ and $+0.19$ on pancreas \texttt{3d\_lowres}, pancreas \texttt{3d\_fullres}, KiTS \texttt{3d\_lowres} and KiTS \texttt{3d\_fullres}, and between the 5th and 95th percentile of patches its output spans a factor of $1.3$ to $2.6$ where the optimum spans $4$ to $80$. At $46$ to $85$ cases it recovers a global temperature with a per-patch jitter, as \citet{ding2021local} report for their own 3D experiment on $40$ brain MRI scans.

%% file: appendix_sec/24_operating.tex
\FloatBarrier
\section{Uncertainty margins}
\label{sec:suppl:operating}

Between the thresholds $0.25$ and $0.75$, a margin of undecided voxels is created. Within a patch, every map of Table~\ref{tab:operating:main} is monotone in $q$, so its margin is an interval of the voxels ranked by $q$, and so is the margin of the posterior.

\paragraph{The score.} To estimate the posterior's margin from the labels, the voxels of each patch are put into equal-count bins of at least $200$ by $q$, each with a Wilson $95\%$ interval for its label frequency, and the number of voxels above each level is bracketed between the highest bin below the level and the lowest above it. A map's margin is compared with this reference by their intersection over union, with each end of the reference taken at the bracket end nearest the map's, so a margin that lies within the bracket scores one. The score is computed on $\mathrm{dilate}(\{q > 0.01\},\,r{=}3)$, where the count above every threshold used is exact, and averaged over patches. Table~\ref{tab:operating:main} reports its mean with a case-level bootstrap standard deviation for the raw output, the label-free map and the fitted maps of Table~\ref{tab:heldout}, all leave-one-case-out. A star marks an image-dependent map whose per-patch difference to its counterpart with one map per model has a case-level bootstrap $95\%$ interval above zero ($2{,}000$ draws).

\paragraph{Results.} On the lesion models, the better of beta and isotonic, fitted as one map per model, is worse than the best image-dependent map by $5$ to $21$ points. Among the image-dependent maps, the
label-free map and the $f$-conditioned isotonic provide the best results.

%% file: appendix_sec/23_budget.tex
\FloatBarrier
\section{How many labels a fitted map needs}
\label{app:budget}

\begin{figure}[!ht]
  \centering
  \includegraphics[width=0.8\textwidth]{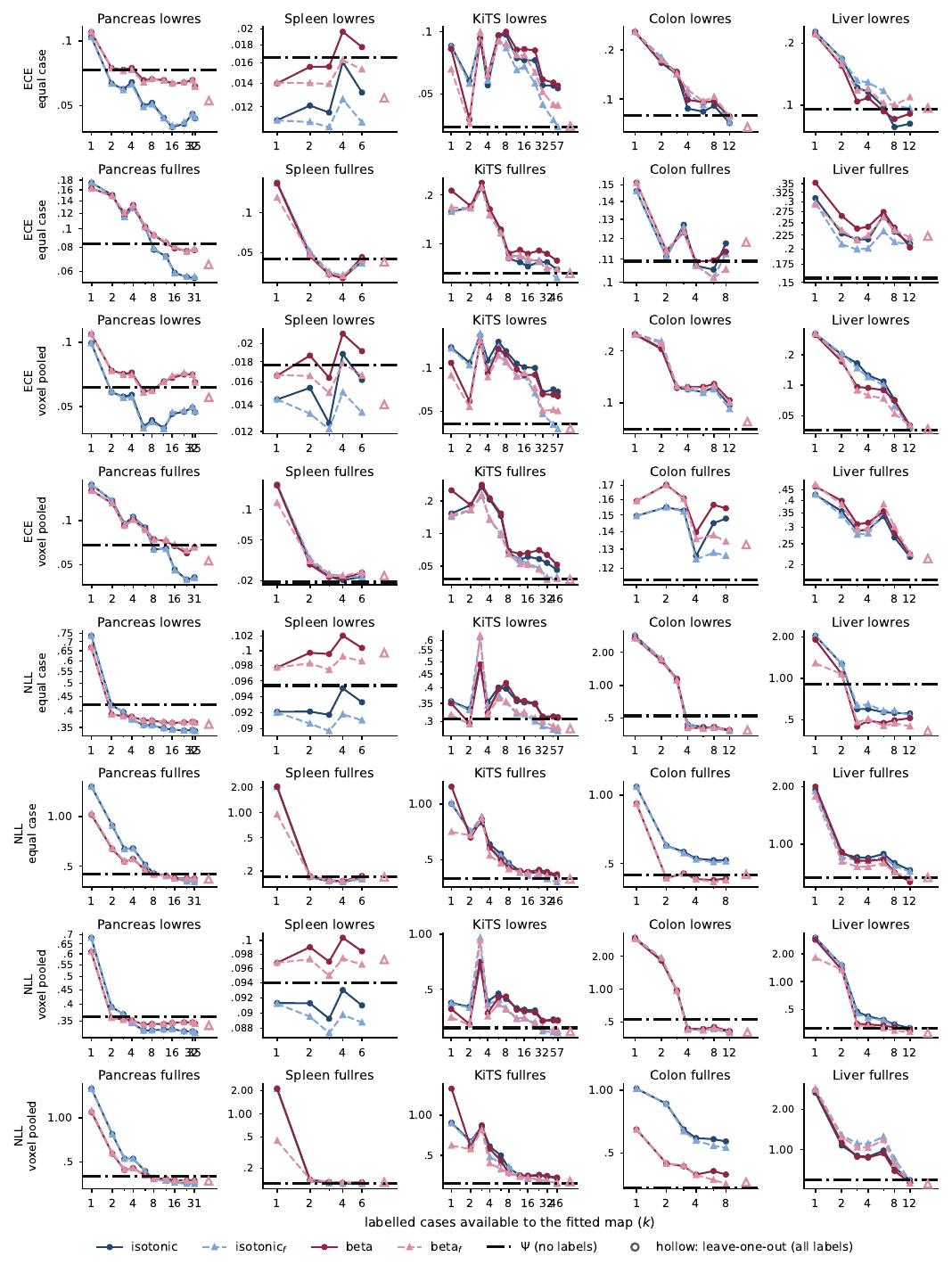}
  \caption{\textbf{ECE and NLL against the label budget.} Rows: metric, weighting (every case equal, or voxels pooled) and configuration; columns: dataset. A third of the cases is held out for evaluation at every $k$. The curves are means over five draws. $\Psi$ (dash-dot) uses no labels. Isotonic and beta are depicted as solid lines. The $f$-conditioned variants are lighter and dashed. Hollow markers are the same families fitted leave-one-case-out on all labels evaluated on the same cases. Both axes are logarithmic.}
  \label{fig:budget}
\end{figure}

We test how many labeled cases a fitted map needs to beat $\Psi$, which uses none, at NLL and ECE. For Figure~\ref{fig:budget}, each fitted family is fitted on $k$ labeled cases while the evaluation cases stay fixed. With every case weighted equally, the best of the four fitted families first beats $\Psi$ by ECE after $1$ to $12$ labeled cases on seven of the ten models, only with the whole fitting pool ($46$ and $57$ cases) on the two KiTS models, and at no budget on liver \texttt{3d\_fullres}; by NLL it does so after $1$ to $12$ cases on nine models and after $32$
on KiTS \texttt{3d\_fullres}.

%% file: appendix_sec/09_ts.tex
\FloatBarrier
\section{The residual the map leaves on training and held-out patches}
\label{sec:suppl:ts}

We continue the finished training of two per-sample-Dice lesion models, KiTS l and Liver l, for $500$ steps at the final learning rate, keep every batch the optimizer steps on, and score the network on exactly those batches afterwards. Each voxel is mapped with the $\Psi_{f,D}$ of its own sample, $(f,D)$ taken from the sample's labels, and the binned label frequency is compared with the binned prediction on whole patches (Table~\ref{tab:insample}). On these training samples, the per-sample map leaves $0.36$ and $0.38$ logits of the raw $2.63$ and $3.63$, where one pooled $(f,D)$ leaves $2.09$ and $2.20$. The gap grows with $f$, and on the largest third of KiTS the pooled map is no better than the raw output ($2.13$ against $2.21$). On the smallest third, lesions of a median $638$ and $129$ voxels, the pooled map is slightly ahead ($0.76$ against $0.89$, $1.21$ against $1.76$). Batches drawn afresh from the training cases agree with the trained-on ones to $0.01$. On held-out samples the per-sample map, still with the labels' $(f,D)$, leaves $0.99$ and $2.46$: this part exists only out of sample, grows with $f$, and is what a fitted rescaling has to remove (Sec.~\ref{sec:exp:residual}). 

\input{tables/tab_insample}

\subsection{Along training}
\label{sec:suppl:epochs}
The derivation assumes outputs at the stationary point of the conditional risk (Remark~\ref{rem:linear}). To see how the map behaves during early training stages, we evaluate archived checkpoints from a single KiTS \texttt{3d\_lowres} training run. $\Psi$ lowers ECE and NLL at every checkpoint, from epoch $10$ on. However, before the end of training, this gain comes from the background voxels.

This split is expected from the map for outputs with a low Dice and is not specific to the training stage. At the small $f$ of a patch, $\Psi$ lowers confident outputs and raises low ones. Lowering a confident output lowers the NLL of a background voxel and raises that of a lesion voxel. When most confident outputs are false positives, as at epochs $10$ and $25$, where $96$ and $93\%$ of the voxels with $q > 1/2$ are background, the gain therefore comes from the background, as it would for a converged model with a similarly low Dice. This experiment hints towards $\Psi$ improving calibration at every stage of training. 

\input{tables/tab_epochs}
\FloatBarrier

%% file: tables/tab_insample.tex
\begin{table}[h]
  \centering\footnotesize
  \setlength{\tabcolsep}{3.5pt}
  \begin{tabular}{ll cccc cccc cccc}
    \toprule
    & & \multicolumn{4}{c}{$\Psi_{f,D}$ per sample} & \multicolumn{4}{c}{one pooled $(f,D)$}
      & \multicolumn{4}{c}{raw output} \\
    \cmidrule(lr){3-6}\cmidrule(lr){7-10}\cmidrule(lr){11-14}
    & & all & s & m & l & all & s & m & l & all & s & m & l \\
    \midrule
    KiTS l  & trained on & 0.36 & 0.89 & 0.50 & 0.33 & 2.09 & 0.76 & 1.18 & 2.13 & 2.63 & 5.70 & 4.85 & 2.21 \\
            & held out   & 0.99 & 0.68 & 0.99 & 2.00 & 1.38 & 0.93 & 0.78 & 1.53 & 5.07 & 6.18 & 5.68 & 5.10 \\
    Liver l & trained on & 0.38 & 1.76 & 0.85 & 0.44 & 2.20 & 1.21 & 1.36 & 2.20 & 3.63 & 7.08 & 6.49 & 3.17 \\
            & held out   & 2.46 & 1.09 & 2.41 & 4.60 & 2.78 & 2.02 & 1.77 & 3.47 & 8.80 & 8.80 & 8.87 & 9.55 \\
    \bottomrule
  \end{tabular}
  \caption{RMSE of $\operatorname{logit}\mathbb{E}[Y\mid q]$ against each prediction (logits,
    bins weighted by inverse variance), over all samples and by thirds of the label foreground
    fraction (s, m, l). Median $f$ per third: $0.0003$, $0.0015$, $0.012$ (KiTS) and $0.000062$, $0.00069$, $0.0071$ (Liver).}
  \label{tab:insample}
\end{table}

%% file: tables/tab_epochs.tex
\begin{table}[h]
  \centering\small
  \setlength{\tabcolsep}{3pt}
  \resizebox{\textwidth}{!}{%
  \begin{tabular}{rccccccccccc}
    \toprule
    & & & & \multicolumn{2}{c}{ECE} & \multicolumn{2}{c}{NLL} & \multicolumn{2}{c}{NLL, lesion} & \multicolumn{2}{c}{NLL, background} \\
    \cmidrule(lr){5-6}\cmidrule(lr){7-8}\cmidrule(lr){9-10}\cmidrule(lr){11-12}
    epoch & pseudo-Dice & patches (cases) & lesion share & raw & $\Psi$ & raw & $\Psi$ & raw & $\Psi$ & raw & $\Psi$ \\
    \midrule
    10 & 0.29 & 653 (94) & 0.04 & 0.519 & 0.178$^{*}$ & 1.620 & 0.315$^{*}$ & 1.90 & 2.18 & 1.636 & 0.253$^{*}$ \\
    25 & 0.35 & 757 (97) & 0.05 & 0.463 & 0.194$^{*}$ & 1.644 & 0.360$^{*}$ & 1.52 & 1.49 & 1.689 & 0.326$^{*}$ \\
    50 & 0.68 & 488 (96) & 0.13 & 0.401 & 0.130$^{*}$ & 1.548 & 0.420$^{*}$ & 1.23 & 1.54 & 1.577 & 0.282$^{*}$ \\
    100 & 0.78 & 354 (91) & 0.18 & 0.247 & 0.030$^{*}$ & 0.963 & 0.315$^{*}$ & 1.56 & 1.38 & 0.905 & 0.161$^{*}$ \\
    1000 & 0.75 & 419 (96) & 0.25 & 0.176 & 0.026$^{*}$ & 0.961 & 0.304$^{*}$ & 1.17 & 1.02 & 0.949 & 0.174$^{*}$ \\
    2000 & 0.82 & 168 (83) & 0.41 & 0.117 & 0.057$^{*}$ & 0.832 & 0.418$^{*}$ & 0.98 & 0.74$^{*}$ & 0.672 & 0.245$^{*}$ \\
    \bottomrule
  \end{tabular}}
  \caption{\textbf{Calibration along training.} Six of the ten archived checkpoints of one KiTS \texttt{3d\_lowres} training (fold~$4$, per-sample Dice, $2000$ epochs; epoch $2000$ is the final model), evaluated as in Table~\ref{tab:heldout}, with the label-free $\Psi(f_{\mathrm{eff}}, D_{\mathrm{eff}})$ solved on the corresponding checkpoint's outputs. The evaluation region depends on the checkpoint's predicted foreground, so the comparison of absolute number are only sensible within rows. $^{*}$: difference to the raw output at $p < .01$ (paired over cases, ECE by bootstrap, NLL by sign-flip permutation).}
  \label{tab:epochs}
\end{table}

%% file: appendix_sec/19_multiclass.tex
\section{More than one foreground channel: the link at $C > 1$}
\label{sec:suppl:multiclass}

\paragraph{The loss.} nnU-Net builds \texttt{DC\_and\_CE\_loss} with \texttt{do\_bg=False} and
unit weights, and its soft Dice ends with a mean over the $C$ foreground channels. The region term
of channel $c$ is therefore scaled by $1/C$, with $a_c = (2-D_c)/2Cf_c$ and $b_c = D_c/2Cf_c$, and
the background channel carries no region pulls.

\paragraph{The coupled map.} The softmax couples the channels, so the map is not
$\Psi_{Cf_c,D_c}$ applied per channel: the balance condition Eq.~\eqref{eq:balance} becomes one
stationarity over the simplex. With $\lambda_0 = 0$ and $\lambda_c = (D_c/2 - \eta_c)/(Cf_c)$, the
per-voxel risk $-\sum_k \eta_k \log p_k + \sum_k \lambda_k p_k$ is stationary at
$p_k = \eta_k/(\lambda_k - \mu)$, with $\mu$ the multiplier of $\sum_k p_k = 1$. Solving for
$\eta$ gives the map $\boldsymbol{\Psi} \colon \mathbf p \mapsto \boldsymbol{\eta}$,
\begin{equation}
  \Psi_0(\mathbf p) = -\mu\,p_0, \qquad
  \Psi_c(\mathbf p) = \frac{p_c\left[\tfrac12 D_c - \mu\,Cf_c\right]}{Cf_c + p_c}, \qquad
  \mu = \frac{B-1}{A},
  \label{eq:mclink}
\end{equation}
with $A = p_0 + \sum_c Cf_c\,p_c/(Cf_c + p_c)$ and $B = \sum_c \tfrac12 D_c\,p_c/(Cf_c + p_c)$.
Since $(f_c, D_c)$ are constants of the image, $\sum_k \Psi_k = 1$ is linear in $\mu$, so $\mu$ has
a closed form. At $C = 1$, Eq.~\eqref{eq:mclink} is Eq.~\eqref{eq:cedicelink}.

\paragraph{Feasibility.} An interior stationary point needs every $\Psi_k > 0$, that is $\mu < 0$,
or $B < 1$. Since $p_c/(Cf_c + p_c) < 1$, $B < \sum_c D_c/2 \le C/2$, so the condition always holds
for $C \le 2$. At $C = 3$ it fails on $0.0004\%$ and $0.003\%$ of the scored voxels of the two KiTS
models, where the output is left uncorrected.

\paragraph{The estimator.} The divisor is the nominal $C$: the channel mean is unconditional, so a
class absent from the patch exerts no pull but still counts. As in \S\ref{sec:estimation}, $f_c$ is
the patch's own $(P_c + S_c)/2N$ under a per-sample Dice and the batch-effective $f_c$ of
Eq.~\eqref{eq:feff} under a pooled one. The pairs $(f_c, D_c)$ are the fixed point of
Eq.~\eqref{eq:fdfixed} per channel, solved jointly because $\boldsymbol{\Psi}$ depends on all of
them through $\mu$, with one change: $S_c$ and $I_c$ are summed over
$\mathrm{dilate}(\arg\max_k p_k = c,\, r{=}3)$, while $P_c$ and $N$ remain whole-patch. Without this
restriction, the small probability a model assigns to a thin class inside a thicker one's
territory, amplified by $D_c/2Cf_c$, creates label mass for it, and the thin channel's $f_c$ came
out $7.7\times$ too large. A channel the patch does not contain then has an empty support, so
$S_c = I_c = 0$, the estimator returns $f_c = P_c/2N$ with $D_c$ at its floor, and
Eq.~\eqref{eq:mclink} suppresses the channel; detecting and excluding such channels instead is
worse.

\paragraph{Results.} Table~\ref{tab:multiclass} applies the link to the three tasks with a native
multi-class version. Without labels, it lowers NLL on every column, by $14$ to $58\%$, and the
classwise ECE on every column but KiTS \texttt{3d\_fullres}, where NLL falls by $20\%$ and ECE
rises slightly ($.0667 \to .0681$). A rescaling chained after the map gives the best NLL on five of
the six columns. The oracle row, the same map at label-measured $(f_c, D_c)$, is better on five of the six columns, by up to
$0.170$ of NLL on liver \texttt{3d\_fullres}. This gap lies in $D_c$: $f_c$ is recovered as at
$C = 1$, whereas $I_c = \sum_v p_{cv} Y_{cv}$, estimated by $\sum_v p_{cv}\Psi_c(\mathbf p_v)$, is
optimistic where the model is confidently wrong, which the output alone cannot tell from confidently
right, and at $C > 1$ the map depends on $D_c$ through $\mu$.

\input{tables/tab_multiclass}

%% file: tables/tab_multiclass.tex
\begin{table}[!ht]
  \centering\small
  \setlength{\tabcolsep}{2pt}
  \resizebox{\textwidth}{!}{%
  \begin{tabular}{lcccccccccccc}
    \toprule
    & \multicolumn{2}{c}{Panc. l ($C{=}2$)} & \multicolumn{2}{c}{Panc. f ($C{=}2$)} & \multicolumn{2}{c}{Liver l ($C{=}2$)} & \multicolumn{2}{c}{Liver f ($C{=}2$)} & \multicolumn{2}{c}{KiTS l ($C{=}3$)} & \multicolumn{2}{c}{KiTS f ($C{=}3$)} \\
    \cmidrule(lr){2-3} \cmidrule(lr){4-5} \cmidrule(lr){6-7} \cmidrule(lr){8-9} \cmidrule(lr){10-11} \cmidrule(lr){12-13}
    method & NLL & ECE & NLL & ECE & NLL & ECE & NLL & ECE & NLL & ECE & NLL & ECE \\
    \midrule
    \rowcolor{blkA} \multicolumn{13}{l}{\emph{label-free: nothing is fitted}\;\footnotesize(bold: best in this block)} \\
    raw output$^{\ast}$ & 1.1388 & .1081 & .8772 & .1216 & .6793 & .0857 & .5235 & .1711 & .4185 & .0369 & .3955 & \textbf{.0667} \\
    $\boldsymbol{\Psi}$ \eqref{eq:mclink}$^{\ast}$ & \textbf{.5656} & \underline{\textbf{.0760}} & \textbf{.4922} & \underline{\textbf{.1081}} & \textbf{.2843} & \underline{\textbf{.0612}} & \textbf{.4485} & \underline{\textbf{.1473}} & \textbf{.1999} & \underline{\textbf{.0256}} & \textbf{.3161} & .0681 \\
    \addlinespace
    \rowcolor{blkA} \multicolumn{13}{l}{\emph{oracle reference: the same map at label-measured $(f_c, D_c)$}\;\footnotesize(excluded from the marks)} \\
    $\boldsymbol{\Psi}$ \eqref{eq:mclink}, measured pair & .5961 & .0714 & .4564 & .0837 & .2250 & .0464 & .2784 & .0905 & .1845 & .0200 & .2263 & .0449 \\
    \addlinespace
    \rowcolor{blkB} \multicolumn{13}{l}{\emph{fitted on held-out labels, one map per model}\;\footnotesize(bold: best in this block)} \\
    beta (one-vs-rest) & .4758 & .0904 & .4827 & .1233 & .3161 & .0838 & .4530 & .1669 & .2516 & .0379 & .3208 & .0704 \\
    isotonic (one-vs-rest) & .4670 & \textbf{.0868} & .4821 & .1238 & .3212 & .0849 & .4558 & .1715 & \textbf{.2507} & .0374 & .3191 & .0729 \\
    Dirichlet & .4713 & .0907 & .4736 & .1206 & \textbf{.3060} & \textbf{.0797} & \underline{\textbf{.4401}} & \textbf{.1606} & .2539 & \textbf{.0373} & \textbf{.3147} & \textbf{.0657} \\
    matrix scaling & \textbf{.4558} & .0868 & \textbf{.4691} & \textbf{.1171} & .3086 & .0806 & .4510 & .1658 & .2555 & .0377 & .3213 & .0692 \\
    \addlinespace
    \rowcolor{blkC} \multicolumn{13}{l}{\emph{a rescaling chained after the $\boldsymbol{\Psi}$ map}\;\footnotesize(bold: beats the same family unchained)} \\
    beta $\circ$ $\boldsymbol{\Psi}$ & \textbf{.4459} & \textbf{.0808} & \textbf{.4750} & \textbf{.1218} & \textbf{.2717} & \textbf{.0719} & \textbf{.4433} & \textbf{.1506} & \textbf{.1942} & \textbf{.0295} & \textbf{.3132} & \textbf{.0664} \\
    isotonic $\circ$ $\boldsymbol{\Psi}$ & \textbf{.4495} & \textbf{.0811} & \textbf{.4706} & \textbf{.1189} & \textbf{.2707} & \textbf{.0710} & \textbf{.4501} & \textbf{.1500} & \textbf{.1945} & \textbf{.0290} & \textbf{.3112} & \textbf{.0659} \\
    Dirichlet $\circ$ $\boldsymbol{\Psi}$ & \underline{\textbf{.4375}} & \textbf{.0812} & \underline{\textbf{.4665}} & \textbf{.1193} & \underline{\textbf{.2630}} & \textbf{.0682} & .4421 & \textbf{.1481} & \underline{\textbf{.1937}} & \textbf{.0276} & \underline{\textbf{.3108}} & \underline{\textbf{.0640}} \\
    \bottomrule
  \end{tabular}%
  }
  \caption{%
    \textbf{The derived link at $C > 1$.} Pancreas and liver at $C = 2$ and KiTS23 at $C = 3$, both
    configurations, in the layout of Table~\ref{tab:heldout}. $\boldsymbol{\Psi}$ is
    Eq.~\eqref{eq:mclink} at the label-free pair of \S\ref{sec:suppl:multiclass}, per sample for
    \texttt{3d\_lowres} and batch-effective for \texttt{3d\_fullres}; rows marked $^{\ast}$ use no
    labels. The oracle row uses the labels only to set $(f_c, D_c)$ and takes no mark. Metrics are
    NLL and the one-vs-rest calibration error averaged over the $C+1$ channels, each a mean over
    patches. Beta and isotonic are fitted one-vs-rest and renormalized;
    Dirichlet~\citep{kull2019beyond} and matrix scaling~\citep{guo2017calibration} are
    multi-class. Every fitted row is leave-one-case-out. Bold as stated in each block header;
    underline marks the column's best.%
  }
  \label{tab:multiclass}
\end{table}

%% file: appendix_sec/04_proofs.tex
\section{Deferred proofs}
\label{sec:proofs}
\paragraph{Proposition~\ref{prop:link} (pulls balance at the minimal risk).}
Let $\ell_1$ and $\ell_0$ be differentiable at $q^\ast$. By Eq.~\eqref{eq:pulls},
$R'(q) = \eta\,\ell_1'(q) + (1-\eta)\,\ell_0'(q) = -\eta\,g_1(q) + (1-\eta)\,g_0(q)$.
At an interior minimum, $R'(q^\ast) = 0$, which is Eq.~\eqref{eq:balance}. Rearranged,
Eq.~\eqref{eq:balance} reads $\eta\,\bigl(g_1(q^\ast) + g_0(q^\ast)\bigr) = g_0(q^\ast)$, and
dividing by $g_1(q^\ast) + g_0(q^\ast)$, which is positive for the losses in this paper (both
pulls are positive on $(0,1)$), gives Eq.~\eqref{eq:psi}. In the terms of
\citet{reid2010composite}, the minimizing output $q^\ast(\eta)$ is the link of the loss and
$\Psi$ is its inverse.

Proposition~\ref{prop:cedice} is Eq.~\eqref{eq:psi} with CE's pulls $1/q$ and $1/(1-q)$ plus the constants of Eq.~\eqref{eq:compound}, multiplied through by $fq(1-q)$ using
$a + b = 1/f$. The decision threshold of Sec.~\ref{sec:map}, the fixed point
$\Psi_{f,D}(D/2) = D/2$, the midpoint slope of Eq.~\eqref{eq:slope} and
Proposition~\ref{prop:collapse} follow from Eq.~\eqref{eq:cedicelink} by direct substitution.
Proposition~\ref{prop:imagedep} is the triangle inequality
$|\Psi_{f,D}(q) - \Psi_{f',D'}(q)| \le |m(q) - \Psi_{f,D}(q)| + |m(q) - \Psi_{f',D'}(q)|$, with
$\eta = \Psi_{f,D}(q)$ on the first image and $\eta = \Psi_{f',D'}(q)$ on the second.

\paragraph{Proposition~\ref{prop:exact} (region pulls).}
By Eqs.~\eqref{eq:pulls} and~\eqref{eq:ab},
$N\,\partial L/\partial q_j = -Y_j\bigl[g_1^{\mathrm{p}}(q_j) + a(Y)\bigr]
+ (1-Y_j)\bigl[g_0^{\mathrm{p}}(q_j) + b(Y)\bigr]$. Taking the expectation given $x$ with
$\mathbb{E}[Y_j\,h(Y) \mid x] = \eta_j\,\mathbb{E}[h(Y) \mid x, Y_j = 1]$ and
$\mathbb{E}[(1-Y_j)\,h(Y) \mid x] = (1-\eta_j)\,\mathbb{E}[h(Y) \mid x, Y_j = 0]$ gives
\[
  N\,\frac{\partial R}{\partial q_j}
  = -\eta_j\bigl(g_1^{\mathrm{p}}(q_j) + a_j\bigr) + (1-\eta_j)\bigl(g_0^{\mathrm{p}}(q_j) + b_j\bigr),
\]
and setting it to zero is Eq.~\eqref{eq:balance} with the stated pulls.

\paragraph{Proposition~\ref{prop:shape} (shape).}
The end slopes $\lambda_0$ and $\lambda_1$ of Sec.~\ref{sec:baselines} are the limits of
Eq.~\eqref{eq:cedicelink} at $q \to 0$ and $q \to 1$, and both exceed $1$. For a beta map, as
$q \to 0$, $\operatorname{logit}\mu = c + \alpha\log q + o(1)$, so $\mu/q \sim e^{c} q^{\alpha-1}$,
which has a finite non-zero limit only at $\alpha = 1$. Symmetrically, as $q \to 1$,
$(1-\mu)/(1-q) \sim e^{-c}(1-q)^{\beta-1}$ forces $\beta = 1$. At $\alpha = \beta = 1$,
$\operatorname{logit}\mu = \operatorname{logit} q + c$, whose end slopes $e^{c}$ and $e^{-c}$
multiply to $1$. Platt and temperature scaling are the beta maps with $\alpha = \beta$.

\paragraph{Proposition~\ref{prop:edges} and Theorem~\ref{thm:criterion} (edges and criterion).}
By Eq.~\eqref{eq:pulls}, $R'(q) = g_1(q)\,\bigl[(1-\eta)\,g_0(q)/g_1(q) - \eta\bigr]$. Under
Assumption~\ref{ass:mono} the bracket is strictly increasing, so $R'$ changes sign at most once,
from negative to positive, and the minimizer is interior exactly when $R'(0^+) < 0 < R'(1^-)$,
that is, when $\eta_{\mathrm{lo}} < \eta < \eta_{\mathrm{hi}}$. For the theorem,
$g_1(0^+) = g_1^{\mathrm{p}}(0^+) + a$ and $g_0(0^+) = g_0^{\mathrm{p}}(0^+) + b$, the latter finite
as the infimum of a non-decreasing function. ($\Leftarrow$) $g_1^{\mathrm{p}}(0^+) = \infty$ makes
$\eta_{\mathrm{lo}} = 0$ in Eq.~\eqref{eq:edges}, and symmetrically $g_0^{\mathrm{p}}(1^-) = \infty$
makes $\eta_{\mathrm{hi}} = 1$. ($\Rightarrow$) If $g_1^{\mathrm{p}}(0^+)$ is finite, $g_0(0^+) \ge
b > 0$ gives $\eta_{\mathrm{lo}} > 0$, and every $\eta < \eta_{\mathrm{lo}}$ has $q^\ast = 0$;
symmetrically, a finite $g_0^{\mathrm{p}}(1^-)$ and $a > 0$ give $\eta_{\mathrm{hi}} < 1$. This is
the only use of $a, b > 0$, which soft Dice satisfies whenever $D > 0$.

\paragraph{Proposition~\ref{prop:oneroot} (one root).}
Write $u = q(1-q)$, $\langle\cdot\rangle$ for the mean over voxels and $\bar q = \langle q\rangle$.
By Eq.~\eqref{eq:cedicelink}, $\Psi_{f,D}(q) = A + DB$ with $A = qf/(f+u)$ and $B = u/(2(f+u))$. The
first equation of Eq.~\eqref{eq:fdfixed} reads $2f - \bar q = \langle A\rangle + D\langle B\rangle$; it
makes the denominator of the second equal to $2Nf$, so the second reads
$Df = \langle qA\rangle + D\langle qB\rangle$. A solution with $f, D > 0$ has $\Psi > 0$, so the second equation gives
$D < 2\langle\Psi\rangle/(\bar q + \langle\Psi\rangle) < 2$, and hence $\Psi < 1$, which is
equivalent to $Dq/2 < f + q$. The first equation then gives $\bar q/2 \le f \le (\bar q + 1)/2$,
and $\langle qB\rangle < \bar q/2 \le f$. On $f \ge \bar q/2$ the two equations therefore define $D$ as
two functions of $f$,
\begin{equation}
  D_1(f) = \frac{2f - \bar q - \langle A\rangle}{\langle B\rangle},
  \qquad
  D_2(f) = \frac{\langle qA\rangle}{f - \langle qB\rangle},
  \label{eq:twocurves}
\end{equation}
and the solutions are their crossings.
\emph{$D_1$ rises.} $\partial_f\langle A\rangle = \langle qu/(f+u)^2\rangle \le \bar q/4f \le
\tfrac12$, by $(f+u)^2 \ge 4fu$, so the numerator of $D_1$ rises with slope at least $\tfrac32$
from a negative value at $f = \bar q/2$. It vanishes at a single $f_1$, beyond which $D_1$, a
positive increasing numerator over the positive decreasing $\langle B\rangle$, increases strictly
to $\infty$.
\emph{$D_2$ falls.} $D_2'$ has the sign of
$\partial_f\langle qA\rangle\,(f - \langle qB\rangle) - \langle qA\rangle\,(1 - \partial_f\langle qB\rangle)$.
Here $\partial_f\langle qA\rangle\,(f - \langle qB\rangle) < \langle q^2uf/(f+u)^2\rangle <
\langle q^2f/(f+u)\rangle = \langle qA\rangle$ and $\partial_f\langle qB\rangle \le 0$, so $D_2$
decreases strictly, towards $0$.
A solution has $D_1(f) = D_2(f) > 0$, hence $f > f_1$, where $D_1 - D_2$ increases strictly from a
negative value at $f_1$ to positive values, so it vanishes exactly once. $D \le 1$ because
$q + \Psi - 2q\Psi = q(1-\Psi) + \Psi(1-q) \ge 0$.

%% file: appendix_sec/28_generalization.tex
\FloatBarrier
\section{Generalization}
\label{sec:suppl:generalization}
Table~\ref{tab:heldout} evaluated one trained network per configuration (lowres/fullres), on fold~$0$ of nnU-Net's five-fold split, on an evaluation region grown from the model's predicted foreground. In this section
we add the evaluation on all five folds for a subset of the datasets (\S\ref{sec:suppl:crossval}). Moreover, we evaluate on a region that also
contains the foreground the model missed (\S\ref{sec:suppl:lyregion}). Finally, we also evaluate the liver models on an external cohort (\S\ref{sec:suppl:external}).

\subsection{Cross-validation}
\label{sec:suppl:crossval}
For colon, liver and KiTS, we trained the remaining four folds (lowres and fullres) with the schedules of Table~\ref{tab:heldout} ($30$ fold models in all) and scored them on their held-out cases as in Table~\ref{tab:heldout}, with every fitted map fitted leave one case out on that fold's labels (Table~\ref{tab:cv}). The label-free map improves on the raw output on every fold of every configuration in both metrics. Chaining a fitted map after $\Psi$ improves compared to $\Psi$ alone on average in every configuration.  Conditioning on $f$ improves every fitted map on average except liver \texttt{3d\_lowres}.

\input{tables/tab_cv}

\subsection{Evaluation region containing the missed foreground}
\label{sec:suppl:lyregion}
The evaluation region of Table~\ref{tab:heldout} is grown from the model's predicted foreground (Sup.~\ref{sec:suppl:roi}). A confidently missed voxel enters the evaluation region only if it lies within three voxels of predicted foreground.  Table~\ref{tab:heldout:ly} repeats the evaluation of Table~\ref{tab:heldout} on the region grown from the foreground of prediction and the label together, $\mathrm{dilate}(\{q>\tfrac12\} \cup \{y=1\},\,r{=}3)$.

\input{tables/tab_heldout_ly_fp}

\subsection{Deployment on an external test set}
\label{sec:suppl:external}
We applied the two liver models of Table~\ref{tab:heldout}, trained on the MSD liver tumor label, unchanged to the CT scans of the Colorectal-Liver-Metastases cohort of The Cancer Imaging Archive (CRLM, $197$ patients;~\citealp{simpson2024preoperative}) and scored against its expert tumor segmentations as in Table~\ref{tab:heldout}, on the $170$ and $152$ cases with at least one patch that passes the table's foreground filter. 

The label-free maps are computed from each CRLM image as on MSD. $D^\star$ and the pooled blend of Eq.~\eqref{eq:feff} use the source model's training statistics (MSD). We evaluate two different types of fitted maps, one fitted on the MSD validation labels and one fitted leave one case out on the new dataset's labels (CRLM). Table~\ref{tab:external:crlm} summarizes the results. 

On CRLM, $\Psi(f_{\mathrm{eff}}, D_{\mathrm{eff}})$ lowers ECE by $41\%$ and $46\%$ and NLL by $43\%$ and $51\%$ against the raw output on \texttt{3d\_lowres} and \texttt{3d\_fullres} (Table~\ref{tab:external:crlm}).

\input{tables/tab_external_crlm}

%% file: tables/tab_cv.tex
\begin{table}[!ht]
  \centering\small
  \setlength{\tabcolsep}{2pt}
  \resizebox{\textwidth}{!}{%
  \begin{tabular}{lcccccccccccc}
    \toprule
    & \multicolumn{2}{c}{KiTS l} & \multicolumn{2}{c}{KiTS f} & \multicolumn{2}{c}{Colon l} & \multicolumn{2}{c}{Colon f} & \multicolumn{2}{c}{Liver l} & \multicolumn{2}{c}{Liver f} \\
    \cmidrule(lr){2-3}\cmidrule(lr){4-5}\cmidrule(lr){6-7}\cmidrule(lr){8-9}\cmidrule(lr){10-11}\cmidrule(lr){12-13}
    method & ECE & NLL & ECE & NLL & ECE & NLL & ECE & NLL & ECE & NLL & ECE & NLL \\
    \midrule
    \rowcolor{blkA} \multicolumn{13}{l}{\emph{no held-out labels: nothing is fitted}\;\footnotesize(bold: best in this block)} \\
    raw output & .111 & .764 & .171 & .828 & .169 & 1.272 & .165 & 1.037 & .144 & 1.312 & .204 & 1.185 \\
    $\Psi(f_{\mathrm{eff}}, D_{\mathrm{eff}})$ & \textbf{.038$^{5}$} & \textbf{.349$^{5}$} & \textbf{.078$^{5}$} & \textbf{.420$^{5}$} & \textbf{.081$^{5}$} & \textbf{.532$^{5}$} & \textbf{.095$^{5}$} & \textbf{.400$^{5}$} & \textbf{.103$^{5}$} & \textbf{.814$^{5}$} & \textbf{.100$^{5}$} & \textbf{.593$^{5}$} \\
    \addlinespace
    \rowcolor{blkB} \multicolumn{13}{l}{\emph{fitted on held-out labels, one map per model}\;\footnotesize(bold: best in this block)} \\
    $\Psi$, $(f,D)$ fitted & .063 & .417 & .072 & .469 & .071 & .426 & \textbf{.070} & \textbf{.390} & .102 & .641 & .105 & .604 \\
    Platt & .052 & .347 & .074 & .448 & \textbf{.044} & .396 & .089 & .397 & .066 & .440 & .107 & .535 \\
    beta & .050 & .346 & .069 & \textbf{.444} & .046 & .396 & .096 & .402 & .061 & .439 & \textbf{.097} & \textbf{.533} \\
    isotonic & \textbf{.047} & \textbf{.344} & \textbf{.065} & .448 & \textbf{.044} & \textbf{.391} & .081 & .417 & \textbf{.058} & \textbf{.438} & .105 & .553 \\
    \addlinespace
    \rowcolor{blkC} \multicolumn{13}{l}{\emph{a fitted map chained after $\Psi$}\;\footnotesize(bold: beats the same family unchained)} \\
    beta $\circ$ $\Psi(f_{\mathrm{eff}}, D_{\mathrm{eff}})$ & \textbf{.029$^{4}$} & \textbf{.308$^{4}$} & \textbf{.041$^{4}$} & \underline{\textbf{.392$^{5}$}} & \underline{\textbf{.033$^{4}$}} & \textbf{.367$^{5}$} & \underline{\textbf{.063$^{5}$}} & \underline{\textbf{.376$^{5}$}} & \textbf{.056$^{4}$} & \textbf{.436$^{3}$} & \textbf{.096$^{3}$} & \underline{\textbf{.527$^{3}$}} \\
    isotonic $\circ$ $\Psi(f_{\mathrm{eff}}, D_{\mathrm{eff}})$ & \textbf{.027$^{4}$} & \underline{\textbf{.301$^{5}$}} & \textbf{.048$^{4}$} & \textbf{.396$^{5}$} & \textbf{.034$^{5}$} & \underline{\textbf{.366$^{5}$}} & \textbf{.065$^{5}$} & \textbf{.388$^{4}$} & \underline{\textbf{.053$^{4}$}} & \underline{\textbf{.410$^{5}$}} & \textbf{.092$^{3}$} & \textbf{.530$^{3}$} \\
    \addlinespace
    \rowcolor{blkD} \multicolumn{13}{l}{\emph{fitted on held-out labels, conditioned on the image}\;\footnotesize(bold: beats the same family unconditioned)} \\
    beta$_{f}$ & \textbf{.031$^{4}$} & \textbf{.307$^{5}$} & \textbf{.049$^{4}$} & \textbf{.404$^{5}$} & \textbf{.039$^{5}$} & \textbf{.381$^{5}$} & \textbf{.078$^{5}$} & \textbf{.396$^{4}$} & .062$^{3}$ & \textbf{.422$^{2}$} & \underline{\textbf{.086$^{3}$}} & \textbf{.530$^{3}$} \\
    isotonic$_{f}$ & \underline{\textbf{.021$^{5}$}} & \textbf{.303$^{5}$} & \underline{\textbf{.038$^{5}$}} & \textbf{.393$^{5}$} & \textbf{.038$^{4}$} & \textbf{.375$^{5}$} & \textbf{.066$^{5}$} & \textbf{.411$^{4}$} & .068$^{2}$ & \textbf{.431$^{2}$} & \textbf{.093$^{5}$} & \textbf{.543$^{3}$} \\
    \bottomrule
  \end{tabular}%
  }
  \caption{\textbf{Five-fold cross-validation.} Mean over the five folds of ECE and NLL, each fold's models are evaluated as in Table~\ref{tab:heldout}. Superscript: the number of folds on which the map is better than the raw output ($\Psi$) or than the same family without the chain or the conditioning (blocks 3 and 4). Bold and underline as in Table~\ref{tab:heldout}.}
  \label{tab:cv}
\end{table}

%% file: tables/tab_heldout_ly_fp.tex
\begin{table}[!ht]
  \centering\small
  \setlength{\tabcolsep}{2pt}
  \resizebox{\textwidth}{!}{%
  \begin{tabular}{lcccccccccccccccccccc}
    \toprule
    & \multicolumn{2}{c}{Panc. l}
    & \multicolumn{2}{c}{Panc. f}
    & \multicolumn{2}{c}{Spleen l}
    & \multicolumn{2}{c}{Spleen f}
    & \multicolumn{2}{c}{KiTS l}
    & \multicolumn{2}{c}{KiTS f}
    & \multicolumn{2}{c}{Colon l}
    & \multicolumn{2}{c}{Colon f}
    & \multicolumn{2}{c}{Liver l}
    & \multicolumn{2}{c}{Liver f} \\
    \cmidrule(lr){2-3}\cmidrule(lr){4-5}\cmidrule(lr){6-7}\cmidrule(lr){8-9}\cmidrule(lr){10-11}\cmidrule(lr){12-13}\cmidrule(lr){14-15}\cmidrule(lr){16-17}\cmidrule(lr){18-19}\cmidrule(lr){20-21}
    method & ECE & NLL & ECE & NLL & ECE & NLL & ECE & NLL & ECE & NLL & ECE & NLL & ECE & NLL & ECE & NLL & ECE & NLL & ECE & NLL \\
    \midrule
    \rowcolor{blkA} \multicolumn{21}{l}{\emph{label-free: nothing is fitted}\;\footnotesize(bold: best in this block)} \\
    raw output$^{\ast}$ & .1232 & .9021 & .1511 & .9590 & .0291 & .1594 & .0690 & .3676 & .1081 & .8021 & .1888 & 1.0112 & .1725 & 1.5720 & .1370 & .9009 & .0961 & .9790 & .1998 & 1.2120 \\
    $\Psi(f^{\star}, D^{\star})$$^{\ast}$ & .0774 & .4853 & .0989 & .5592 & \textbf{.0171} & .1072 & .0495 & .2717 & .0831 & .4731 & .1563 & .7020 & .1294 & .8271 & .0897 & .4484 & .0730 & \textbf{.6417} & .1744 & .8329 \\
    $\Psi(f_{\mathrm{eff}}, D^{\star})$$^{\ast}$ & .0718 & \textbf{.4712} & .0801 & \textbf{.5020} & .0180 & .1027 & \textbf{.0352} & \underline{\textbf{.2178}} & .0551 & .3568 & .1119 & \textbf{.4735} & .1147 & \textbf{.8174} & .0740 & .3721 & .0706 & .6718 & .1493 & .6728 \\
    $\Psi(f_{\mathrm{eff}}, D_{\mathrm{eff}})$$^{\ast}$ & \textbf{.0711} & .4719 & \textbf{.0789} & .5023 & .0176 & \textbf{.1020} & .0483 & .2332 & \textbf{.0351} & \textbf{.3479} & \textbf{.0980} & .4738 & \textbf{.1092} & .8263 & \textbf{.0716} & \textbf{.3676} & \textbf{.0648} & .6708 & \textbf{.1227} & \textbf{.6440} \\
    \addlinespace
    \rowcolor{blkB} \multicolumn{21}{l}{\emph{fitted on held-out labels, one map per model}\;\footnotesize(bold: best in this block)} \\
    $\Psi$, $(f,D)$ fitted & .0648 & .4015 & .0649 & .4513 & .0128 & .1087 & .0389 & .2380 & .0645 & .3767 & \textbf{.0804} & \textbf{.4908} & \textbf{.0958} & .5370 & \textbf{.0508} & .3772 & .0726 & .6069 & .1350 & .6359 \\
    Platt & .0421 & .3523 & \underline{\textbf{.0521}} & \textbf{.4108} & .0132 & .1149 & .0427 & .2413 & .0517 & .3266 & .0991 & .4940 & .0977 & \textbf{.4511} & .0718 & .3718 & .0549 & .3657 & .1202 & .5303 \\
    beta & .0412 & .3473 & .0691 & .4235 & .0108 & .1110 & .0386 & .2348 & .0590 & .3259 & .1011 & .4956 & .0987 & .4590 & .0676 & \textbf{.3716} & .0516 & .3622 & \textbf{.0989} & \textbf{.5169} \\
    isotonic & \underline{\textbf{.0081}} & \textbf{.3284} & .0683 & .4154 & \textbf{.0045} & \textbf{.1044} & \underline{\textbf{.0313}} & \textbf{.2315} & \textbf{.0495} & \textbf{.3216} & .0880 & .4926 & .1094 & .4604 & .0637 & .4040 & \textbf{.0398} & \textbf{.3608} & .1193 & .5915 \\
    \addlinespace
    \rowcolor{blkC} \multicolumn{21}{l}{\emph{a rescaling chained after a $\Psi$ map}\;\footnotesize(bold: beats the same family unchained)} \\
    beta $\circ$ $\Psi_{(f,D)\ \mathrm{fitted}}$ & \textbf{.0100$^{*}$} & \textbf{.3284$^{*}$} & \textbf{.0672} & \textbf{.4144} & \textbf{.0061$^{*}$} & \textbf{.1036$^{*}$} & \textbf{.0335} & \textbf{.2280} & .0702 & .3444 & .1037 & .5228 & \textbf{.0809} & .5055 & \textbf{.0594} & .3971 & .0577 & .4292 & .1121 & .5605 \\
    beta $\circ$ $\Psi(f_{\mathrm{eff}}, D_{\mathrm{eff}})$ & \textbf{.0233$^{*}$} & \textbf{.3326$^{*}$} & \textbf{.0644} & \textbf{.4090$^{*}$} & \textbf{.0035} & \textbf{.0953$^{*}$} & .0442 & \textbf{.2255} & \underline{\textbf{.0317}} & \underline{\textbf{.2776$^{*}$}} & \underline{\textbf{.0626}} & \textbf{.4316$^{*}$} & \textbf{.0802} & \textbf{.4549} & \underline{\textbf{.0422}} & \textbf{.3387} & \textbf{.0480} & .3789 & .1007 & \underline{\textbf{.5120}} \\
    isotonic $\circ$ $\Psi(f_{\mathrm{eff}}, D_{\mathrm{eff}})$ & .0090 & \underline{\textbf{.3279}} & \textbf{.0666} & \underline{\textbf{.4065}} & \underline{\textbf{.0034}} & \underline{\textbf{.0934}} & .0486 & .2327 & \textbf{.0433} & \textbf{.2821$^{*}$} & \textbf{.0859} & \underline{\textbf{.4304$^{*}$}} & \underline{\textbf{.0712}} & \underline{\textbf{.4439}} & \textbf{.0521} & \underline{\textbf{.3340}} & \underline{\textbf{.0328}} & \textbf{.3345} & \underline{\textbf{.0982}} & \textbf{.5485} \\
    \addlinespace
    \rowcolor{blkD} \multicolumn{21}{l}{\emph{fitted on held-out labels, conditioned on the image\textquotesingle s $f$}\;\footnotesize(bold: beats the same family unconditioned)} \\
    beta$_{f}$ & \textbf{.0387} & .3479 & \textbf{.0684} & \textbf{.4226} & .0120 & \textbf{.1101} & .0399 & \textbf{.2332} & \textbf{.0437} & \textbf{.3014} & \textbf{.0803} & \textbf{.4531} & \textbf{.0774} & \textbf{.4540} & \textbf{.0455} & \textbf{.3574} & \textbf{.0451} & \underline{\textbf{.3228}} & .1350 & .5603 \\
    isotonic$_{f}$ & .0092 & .3285 & \textbf{.0670} & \textbf{.4133} & .0063 & \textbf{.1027} & .0344 & \textbf{.2309} & \textbf{.0362} & \textbf{.2919$^{*}$} & \textbf{.0857} & \textbf{.4395$^{*}$} & \textbf{.0893} & \textbf{.4545} & \textbf{.0483} & \textbf{.3901} & .0493 & \textbf{.3557} & .1386 & .6092 \\
    \midrule
    hard Dice at $0.5$, whole scan & \multicolumn{2}{c}{0.860} & \multicolumn{2}{c}{0.864} & \multicolumn{2}{c}{0.969} & \multicolumn{2}{c}{0.971} & \multicolumn{2}{c}{0.902} & \multicolumn{2}{c}{0.865} & \multicolumn{2}{c}{0.648} & \multicolumn{2}{c}{0.688} & \multicolumn{2}{c}{0.715} & \multicolumn{2}{c}{0.638} \\
    sd $\log f$ (sampler) & \multicolumn{2}{c}{0.48} & \multicolumn{2}{c}{0.51} & \multicolumn{2}{c}{0.44} & \multicolumn{2}{c}{0.45} & \multicolumn{2}{c}{1.76} & \multicolumn{2}{c}{1.56} & \multicolumn{2}{c}{1.10} & \multicolumn{2}{c}{1.03} & \multicolumn{2}{c}{2.02} & \multicolumn{2}{c}{2.16} \\
    \bottomrule
  \end{tabular}%
  }
  \caption{Table~\ref{tab:heldout} recomputed on the label-inclusive evaluation region
    $\mathrm{dilate}(\{q>\tfrac12\} \cup \{y=1\},\,r{=}3)$, which adds the foreground the model
    missed to the region the shipped table scores. Same fits, same rows, same patches, same case
    weighting; only the scored voxels change. Every mark keeps the meaning it has in
    Table~\ref{tab:heldout}.}
  \label{tab:heldout:ly}
\end{table}

%% file: tables/tab_external_crlm.tex
\begin{table}[!ht]
  \centering\small
  \setlength{\tabcolsep}{3pt}
  \resizebox{\textwidth}{!}{%
  \begin{tabular}{lcccccccc}
    \toprule
    & \multicolumn{4}{c}{maps fitted on MSD, applied unchanged} & \multicolumn{4}{c}{maps fitted on CRLM, leave one case out} \\
    \cmidrule(lr){2-5}\cmidrule(lr){6-9}
    & \multicolumn{2}{c}{Liver l ($n=170$)} & \multicolumn{2}{c}{Liver f ($n=152$)} & \multicolumn{2}{c}{Liver l ($n=170$)} & \multicolumn{2}{c}{Liver f ($n=152$)} \\
    \cmidrule(lr){2-3}\cmidrule(lr){4-5}\cmidrule(lr){6-7}\cmidrule(lr){8-9}
    map & ECE & NLL & ECE & NLL & ECE & NLL & ECE & NLL \\
    \midrule
    \rowcolor{blkA} \multicolumn{9}{l}{\emph{no held-out labels: nothing is fitted}\;\footnotesize(bold: best in this block)} \\
    raw output & .147 & 1.354 & .225 & 1.558 & .147 & 1.354 & .225 & 1.558 \\
    $\Psi(f^{\star}, D^{\star})$ & .117 & .817 & .185 & 1.067 & .117 & .817 & .185 & 1.067 \\
    $\Psi(f_{\mathrm{eff}}, D^{\star})$ & .088 & \textbf{.744} & .130 & .773 & .088 & \textbf{.744} & .130 & .773 \\
    $\Psi(f_{\mathrm{eff}}, D_{\mathrm{eff}})$ & \textbf{.087} & .774 & \textbf{.122} & \textbf{.770} & \textbf{.087} & .774 & \textbf{.122} & \textbf{.770} \\
    \addlinespace
    \rowcolor{blkB} \multicolumn{9}{l}{\emph{fitted on held-out labels, one map per model}\;\footnotesize(bold: best in this block)} \\
    $\Psi$, $(f,D)$ fitted & .115 & .781 & .131 & .783 & .085 & .544 & .110 & .732 \\
    temperature & .107 & .503 & .091 & .570 & .074 & .428 & .091 & .570 \\
    Platt & .109 & .501 & .100 & .577 & .038 & \textbf{.404} & .079 & .558 \\
    beta & .109 & .501 & \textbf{.076} & \textbf{.556} & .037 & \textbf{.404} & .070 & \textbf{.551} \\
    isotonic & \textbf{.095} & \textbf{.472} & .107 & .620 & \textbf{.034} & .405 & \textbf{.060} & \textbf{.551} \\
    \addlinespace
    \rowcolor{blkC} \multicolumn{9}{l}{\emph{a fitted map chained after $\Psi$}\;\footnotesize(bold: beats the same family unchained)} \\
    beta $\circ$ $\Psi(f_{\mathrm{eff}}, D_{\mathrm{eff}})$ & \textbf{.070$^{*}$} & \textbf{.499} & \textbf{.066} & \textbf{.554} & \textbf{.025} & .404 & \textbf{.039} & \textbf{.523$^{*}$} \\
    isotonic $\circ$ $\Psi(f_{\mathrm{eff}}, D_{\mathrm{eff}})$ & \textbf{.064$^{*}$} & \underline{\textbf{.421$^{*}$}} & \underline{\textbf{.065$^{*}$}} & \underline{\textbf{.534$^{*}$}} & \textbf{.015} & \textbf{.387$^{*}$} & \textbf{.036} & \textbf{.519$^{*}$} \\
    \addlinespace
    \rowcolor{blkD} \multicolumn{9}{l}{\emph{fitted on held-out labels, conditioned on the image}\;\footnotesize(bold: beats the same family unconditioned)} \\
    beta$_{f}$ & \textbf{.051$^{*}$} & \underline{\textbf{.421$^{*}$}} & .117 & .599 & \textbf{.031} & \textbf{.390$^{*}$} & \textbf{.036} & \textbf{.523$^{*}$} \\
    isotonic$_{f}$ & \underline{\textbf{.049$^{*}$}} & \textbf{.422$^{*}$} & .128 & .624 & \underline{\textbf{.014}} & \underline{\textbf{.386$^{*}$}} & \underline{\textbf{.021$^{*}$}} & \underline{\textbf{.518$^{*}$}} \\
    \midrule
    hard Dice at $0.5$, scored patches & \multicolumn{2}{c}{.699} & \multicolumn{2}{c}{.698} & \multicolumn{2}{c}{.699} & \multicolumn{2}{c}{.698} \\
    cases improved, ECE$_{\mathrm{case}}$ / NLL & \multicolumn{2}{c}{68\% / 91\%} & \multicolumn{2}{c}{88\% / 95\%} & \multicolumn{2}{c}{68\% / 91\%} & \multicolumn{2}{c}{88\% / 95\%} \\
    \bottomrule
  \end{tabular}%
  }
  \caption{\textbf{External test set.} Results for the two liver models of Table~\ref{tab:heldout} (trained on MSD) applied unchanged to the TCIA CRLM cohort and evaluated on CRLM as in Table~\ref{tab:heldout}. Left: the fitted maps are fitted once on the MSD validation labels applied directly to CRLM. Right: the maps are fitted leave one case out on CRLM labels. The label-free maps use no label of either dataset. Bold, stars and underline as in Table~\ref{tab:heldout}. The last two rows show the model's hard Dice on the evaluated patches and the fraction of cases on which $\Psi(f_{\mathrm{eff}}, D_{\mathrm{eff}})$ lowers ECE and NLL against the raw output.}
  \label{tab:external:crlm}
\end{table}

%% file: appendix_sec/29_lossvar.tex
\FloatBarrier
\section{Other compound losses and backbones}
\label{sec:suppl:lossvar}
Proposition~\ref{prop:link} holds for any loss whose gradient at a voxel is a pull up $g_1$ when its label is $1$ and a pull down $g_0$ when it is $0$, and Proposition~\ref{prop:exact} for any region term that couples the voxels through global sums. Evaluating the region pulls at the mean sums, as Eq.~\eqref{eq:compound} does for soft Dice, therefore gives a calibration map $\Psi = g_0/(g_1 + g_0)$ for other compound losses as well. We derived the maps for three further losses and evaluate them on KiTS. Moreover, we also evaluate three additional segmentation backbones to test if the maps work across architectures. 

\paragraph{The maps.}
With $f = (P+S)/2N$ and $D = 2I/(P+S)$ as in Eq.~\eqref{eq:compound}, the pulls are, per voxel and
with the factor $N$ of Eq.~\eqref{eq:ab}:
\begin{itemize}
  \item CE $+\, w \cdot$Dice: \\
  $a = w(2-D)/(2f)$ and $b = wD/(2f)$, so the map is $\Psi_{f/w,\,D}$ of
  Eq.~\eqref{eq:cedicelink}.
  \item Focal loss~\citep{lin2017focal} with $\gamma = 2$ in place of CE: \\
  $g_1^{\mathrm{p}} = d(q)/q$ and $g_0^{\mathrm{p}} = d(1-q)/(1-q)$, with $d(u) = (1-u)^\gamma - \gamma (1-u)^{\gamma-1} u \log u$.
  \item Soft Jaccard $J = I/U$, $U = P + S - I = Nf(2-D)$, in place of soft Dice: \\
  $a = 1/\bigl(f(2-D)\bigr)$
  and $b = D/\bigl(f(2-D)^2\bigr)$.
  \item Soft Dice with a squared denominator, $2I/(Q+S)$ with $Q = \sum_i q_i^2$~\citep{milletari2016v}:\\ 
  $a = \alpha - \beta q$ and $b = \beta q$, with $\alpha = 2N/(Q+S)$ and $\beta = 4NI/(Q+S)^2$. 
\end{itemize}

\begin{figure}[!ht]
  \centering
  \includegraphics[width=\linewidth]{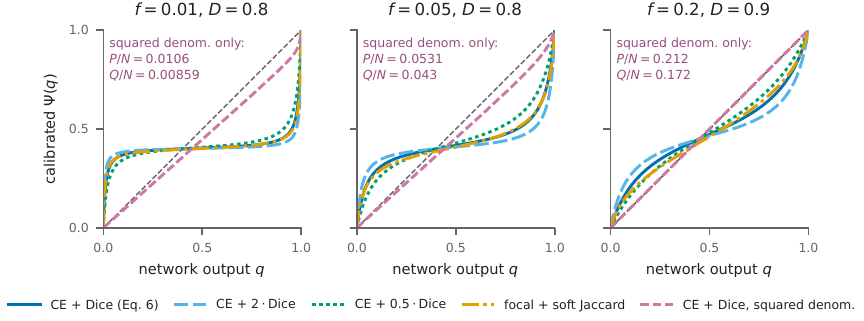}
  \caption{\textbf{The derived maps of the five compound losses} at three pairs $(f, D)$, against the network output $q$. The squared-denominator Dice is also parameterized by the mean output $P/N$ and the mean squared output $Q/N$. $P/N$ and $Q/N$ are displayed in each panel and set to the medians measured on the KiTS model trained with this loss ($P/N = 1.06\,f$, $Q/P = 0.81$). The other four maps depend only on $(f, D)$.}
  \label{fig:lossmaps}
\end{figure}

The label-free pair is the fixed point of Eq.~\eqref{eq:fdfixed} with the loss-specific map in place of $\Psi_{f,D}$.  Figure~\ref{fig:lossmaps} shows the five maps at three pairs $(f, D)$.

\paragraph{Setup.}
All models are KiTS \texttt{3d\_lowres}, fold~$0$, evaluated like Table~\ref{tab:heldout}. The four U-Net variants are nnU-Net's standard trainer with only the loss replaced, trained for $2000$ epochs like the KiTS model of Table~\ref{tab:heldout}. The transformers Primus-M and PrimusV3-S~\citep{wald2026primus} and the convolutional MedNeXt-B~\citep{roy2023mednext} (kernel size $3$, trained from scratch) are trained with nnU-Net's CE + Dice for $1000$ epochs, Primus-M
with a peak learning rate of $3\cdot 10^{-5}$, since the default $3\cdot 10^{-4}$ diverged, and MedNeXt-B with its published optimizer settings (AdamW, learning rate $10^{-3}$). The uncertainty margins are scored as in Table~\ref{tab:operating:main}.

\paragraph{Results.}
The derived map reduces ECE and NLL relative to the raw output across all seven new configurations (Table~\ref{tab:lossvar}), with significant reductions across all but the model trained with the squared-denominator Dice. That model's raw output is the best-calibrated of the eight models in Table~\ref{tab:lossvar} ($0.052$/$0.322$), which is expected, given that the derived calibration map is extremely close to the perfectly calibrated identity function (Figure~\ref{fig:lossmaps}).

For the three backbones, the CE + Dice map applies unchanged, reducing ECE by $44$ to $55\%$ and NLL by $51$ to $62\%$. On the uncertainty margins (Table~\ref{tab:lossvar:margin}), the derived map lies above the raw output on all seven new configurations. 

\input{tables/tab_lossvar}
\input{tables/tab_lossvar_margin}

%% file: tables/tab_lossvar.tex
\begin{table}[!ht]
  \centering\small
  \setlength{\tabcolsep}{4pt}
  \begin{tabular}{lccccc}
    \toprule
    & & \multicolumn{2}{c}{raw output} & \multicolumn{2}{c}{derived map} \\
    \cmidrule(lr){3-4}\cmidrule(lr){5-6}
    model & Dice & ECE & NLL & ECE & NLL \\
    \midrule
    U-Net, CE + Dice (Table~\ref{tab:heldout}) & .837 & .105 & .718 & .023$^{*}$ & .289$^{*}$ \\
    \addlinespace
    \multicolumn{6}{l}{\emph{other losses, same U-Net}} \\
    CE + $2\cdot$Dice & .816 & .107 & .767 & .036$^{*}$ & .328$^{*}$ \\
    CE + $0.5\cdot$Dice & .845 & .111 & .688 & .025$^{*}$ & .286$^{*}$ \\
    focal + soft Jaccard & .842 & .106 & .879 & .054$^{*}$ & .395$^{*}$ \\
    CE + Dice, squared denominator & .825 & .052 & .322 & .028 & .267 \\
    \addlinespace
    \multicolumn{6}{l}{\emph{other backbones, CE + Dice}} \\
    Primus-M & .746 & .129 & .902 & .059$^{*}$ & .412$^{*}$ \\
    PrimusV3-S & .802 & .112 & .890 & .063$^{*}$ & .437$^{*}$ \\
    MedNeXt-B & .831 & .121 & .928 & .055$^{*}$ & .356$^{*}$ \\
    \bottomrule
  \end{tabular}
  \caption{\textbf{Other compound losses and backbones.} KiTS \texttt{3d\_lowres}, evaluated as in Table~\ref{tab:heldout}. The label-free maps are derived for the model's specific training loss (Sup.~\ref{sec:suppl:lossvar}). Each model is scored on the patches where it predicts foreground, so the scored cases differ slightly between models ($80$ to $90$ of the $98$ validation cases). $^{*}$: difference to the raw output at $p < .01$ (paired over cases, ECE by bootstrap, NLL by sign-flip permutation).}
  \label{tab:lossvar}
\end{table}

%% file: tables/tab_lossvar_margin.tex
\begin{table}[!ht]
  \centering\small
  \setlength{\tabcolsep}{3pt}
  \resizebox{\textwidth}{!}{%
  \begin{tabular}{lrcccccc}
    \toprule
    & & & \multicolumn{2}{c}{one map per model} & \multicolumn{3}{c}{image-dependent} \\
    \cmidrule(lr){4-5}\cmidrule(lr){6-8}
    model & $n$ & raw & beta & isotonic & $\Psi$ & isotonic$_f$ & beta$_f$ \\
    \midrule
    U-Net, CE + Dice (Table~\ref{tab:heldout}) & 141 & $.14_{\pm .03}$ & $.26_{\pm .03}$ & $.30_{\pm .03}$ & $\mathbf{.42}_{\pm .04}^\ast$ & $.34_{\pm .03}$ & $.35_{\pm .04}^\ast$ \\
    \addlinespace
    \multicolumn{8}{l}{\emph{other losses, same U-Net}} \\
    CE + $2\cdot$Dice & 136 & $.14_{\pm .03}$ & $.36_{\pm .04}$ & $.37_{\pm .04}$ & $\mathbf{.44}_{\pm .04}$ & $.37_{\pm .04}$ & $.35_{\pm .04}$ \\
    CE + $0.5\cdot$Dice & 131 & $.09_{\pm .01}$ & $.24_{\pm .03}$ & $.30_{\pm .03}$ & $\mathbf{.38}_{\pm .04}^\ast$ & $.34_{\pm .04}^\ast$ & $.31_{\pm .04}^\ast$ \\
    focal + soft Jaccard & 128 & $.10_{\pm .02}$ & $.27_{\pm .03}$ & $.30_{\pm .04}$ & $\mathbf{.37}_{\pm .04}^\ast$ & $.34_{\pm .04}^\ast$ & $.29_{\pm .03}$ \\
    CE + Dice, squared denominator & 238 & $.56_{\pm .04}$ & $.58_{\pm .04}$ & $.58_{\pm .04}$ & $\mathbf{.63}_{\pm .04}^\ast$ & $.57_{\pm .03}$ & $.56_{\pm .03}$ \\
    \addlinespace
    \multicolumn{8}{l}{\emph{other backbones, CE + Dice}} \\
    Primus-M & 239 & $.26_{\pm .04}$ & $.36_{\pm .03}$ & $.35_{\pm .03}$ & $\mathbf{.53}_{\pm .04}^\ast$ & $.48_{\pm .04}^\ast$ & $\mathbf{.53}_{\pm .04}^\ast$ \\
    PrimusV3-S & 154 & $.21_{\pm .05}$ & $.32_{\pm .04}$ & $.33_{\pm .04}$ & $\mathbf{.52}_{\pm .05}^\ast$ & $.44_{\pm .04}^\ast$ & $.42_{\pm .03}^\ast$ \\
    MedNeXt-B & 126 & $.08_{\pm .01}$ & $.26_{\pm .04}$ & $.27_{\pm .04}$ & $\mathbf{.36}_{\pm .04}^\ast$ & $.33_{\pm .04}^\ast$ & $.32_{\pm .04}^\ast$ \\
    \bottomrule
  \end{tabular}%
  }
  \caption{\textbf{Uncertainty margins of the other compound losses and backbones.} Evaluation, \textbf{bolding} and $^{*}$ as in Table~\ref{tab:operating:main} for the models of Table~\ref{tab:lossvar}. $\Psi$ is the map of the used training loss with its own label-free pair. $n$: patches with at least $400$ scored voxels. Each model is scored on the patches that pass this filter based on its predictions, consequently $n$ differs between models. Within a row, all maps are scored on the same patches against the label-derived posterior of that model's output, so only comparisons within rows are meaningful.}
  \label{tab:lossvar:margin}
\end{table}

%% file: appendix_sec/30_annotators.tex
\FloatBarrier
\section{Training and evaluation against independent annotations}
\label{sec:suppl:annotators}
KiTS23 provides three independent annotations for $333$ of $560$ tumors. On these tumors, the number $c \in \{0, 1, 2, 3\}$ of annotators who mark a voxel gives the probability $c/3$ that a randomly chosen annotator marks it. The KiTS label is their majority vote, $1\{c \ge 2\}$.

\paragraph{Setup.}
We train three KiTS \texttt{3d\_lowres} models on fold~$0$ for $1000$ epochs with nnU-Net's CE\,$+$\,Dice: on the KiTS label, on the mask of one annotator drawn at random for every training sample, and on the soft target $c/3$, with the cross-entropy and the soft Dice against a $c/3$ ground truth. Cases with one annotation per tumor keep the KiTS label in all three. For the random annotator, the posterior $\eta$ of Eq.~\eqref{eq:balance} is $c/3$, while the region pulls vary with the drawn mask. For the soft target, the Dice is computed against the marginal labels, so Eq.~\eqref{eq:compound} holds exactly~\citep{nordstrom2023softdice}.

\paragraph{Evaluation.}
All three models are evaluated on the same voxels from the held-out cases that have three annotations. A tile enters if the output of any model admits it, and the scored region is the union of the models' evaluation regions. In two cases, the models trained on random annotators and on the soft target predict confident foreground far from the kidneys, in air next to the legs and in thigh tissue. As these predictions are unrelated to the kidney, we remove all voxels farther than $2$\,cm from the KiTS kidney, tumor, and cyst labels from the evaluation and the fits. Every map is scored there against $c/3$. $\Psi$ uses each model's own label-free $(f, D)$ on every tile. Beta, isotonic regression, and their versions conditioned on $f$ are fitted leave one case out on $c/3$ (on the KiTS label where a case has one annotation). The margin of a map, its ring $0.25 < m \le 0.75$, is compared with the ring of $c/3$, the voxels on which the annotators disagree ($c \in \{1, 2\}$), on patches with at least $400$ scored voxels, as in Table~\ref{tab:operating:main}, and some annotator disagreement. As an upper bound, we fit the annotator-derived posterior on each patch itself, by isotonic regression of $c/3$ on $q$. 

\paragraph{Results.}
Without labels, $\Psi$ halves the ECE and cross-entropy (CE) of all three models, including the two trained with real-world label uncertainty (Table~\ref{tab:annot:training}). For these two, the maps fitted on held-out $c/3$ and conditioned on $f$ reach a lower ECE and CE. The margin IoU against the annotators' disagreement rises from $.04$--$.05$ to $.17$--$.18$ but stays low for every map. Calibration does not limit it: the annotator-derived posterior, an oracle fitted on each patch with its annotations, reaches only $.20$--$.21$, as the output $q$ only partly separates the voxels on which the annotators disagree.

\paragraph{Volume spread between annotators.}
We use the annotations to measure, in a realistic scenario, how much a mask's volume varies for a fixed image (the quantity on which the approximation of Eq.~\eqref{eq:compound} depends, Sup.~\ref{sec:suppl:volfluct}). Over the $333$ tumors, the relative standard deviation of the three volumes has a median of $3.2\%$ and a $90$th percentile of $7.4\%$ ($7.0\%$ and $11.5\%$ for the seven tumors with a volume under $1$\,ml). These spreads are far below the spreads at which the approximation's errors start to grow strongly in our synthetic experiments (Sup.~\ref{sec:suppl:volfluct}).

\input{tables/tab_annot_training}

%% file: tables/tab_annot_training.tex
\begin{table}[!ht]
  \centering\small
  \setlength{\tabcolsep}{3pt}
  \resizebox{\textwidth}{!}{%
  \begin{tabular}{lccccccccc}
    \toprule
    & \multicolumn{3}{c}{trained on KiTS label} & \multicolumn{3}{c}{trained on random annotator} & \multicolumn{3}{c}{trained on soft target $c/3$} \\
    \cmidrule(lr){2-4}\cmidrule(lr){5-7}\cmidrule(lr){8-10}
    map & ECE & CE & margin IoU & ECE & CE & margin IoU & ECE & CE & margin IoU \\
    \midrule
    \multicolumn{10}{l}{\emph{no held-out labels}} \\
    raw output & .068 & .441 & $.05_{\pm .00}$ & .089 & .603 & $.05_{\pm .00}$ & .099 & .742 & $.04_{\pm .00}$ \\
    $\Psi(f_{\mathrm{eff}}, D_{\mathrm{eff}})$ & \textbf{.020} & \textbf{.218} & $\mathbf{.17}_{\pm .02}$ & .040 & .285 & $\mathbf{.18}_{\pm .02}^\ast$ & .047 & .368 & $\mathbf{.18}_{\pm .02}^\ast$ \\
    \addlinespace
    \multicolumn{10}{l}{\emph{fitted on held-out $c/3$, one map per model}} \\
    beta & .063 & .262 & $.12_{\pm .01}$ & .077 & .313 & $.13_{\pm .01}$ & .071 & .349 & $.11_{\pm .01}$ \\
    isotonic & .053 & .249 & $.14_{\pm .01}$ & .047 & .307 & $.14_{\pm .01}$ & .056 & .327 & $.14_{\pm .01}$ \\
    \addlinespace
    \multicolumn{10}{l}{\emph{fitted on held-out $c/3$, conditioned on $f$}} \\
    beta$_{f}$ & .030 & .228 & $.16_{\pm .02}^\ast$ & \textbf{.023} & .278 & $.16_{\pm .02}$ & \textbf{.033} & .298 & $.14_{\pm .01}^\ast$ \\
    isotonic$_{f}$ & .025 & \textbf{.218} & $\mathbf{.17}_{\pm .02}^\ast$ & .036 & \textbf{.274} & $.17_{\pm .02}$ & .036 & \textbf{.286} & $.17_{\pm .01}^\ast$ \\
    \midrule
    annotator-derived posterior &  &  & $.20_{\pm .02}$ &  &  & $.21_{\pm .02}$ &  &  & $.21_{\pm .02}$ \\
    hard Dice, three annotations (majority) & \multicolumn{3}{c}{.854} & \multicolumn{3}{c}{.862} & \multicolumn{3}{c}{.871} \\
    hard Dice, all held-out cases (KiTS label) & \multicolumn{3}{c}{.787} & \multicolumn{3}{c}{.778} & \multicolumn{3}{c}{.795} \\
    margin patches & \multicolumn{3}{c}{66 (48 cases)} & \multicolumn{3}{c}{66 (48 cases)} & \multicolumn{3}{c}{66 (48 cases)} \\
    \bottomrule
  \end{tabular}%
  }
  \caption{\textbf{Training and evaluation against three independent annotations.} KiTS \texttt{3d\_lowres}, fold~$0$, $1000$ epochs, trained (1) on the KiTS label (the annotators' majority vote), (2) on the mask of an annotator drawn at random, or (3) on the annotator probability $c/3$. Every map is evaluated against $c/3$ on the same voxels for all three models, the union of their evaluation regions within $2$\,cm of the kidney on the held-out cases that have three independent annotations. CE: cross-entropy; $\pm$: case-level bootstrap standard deviation of the mean over patches. $^\ast$ is defined as in Table~\ref{tab:operating:main}, \textbf{bold} is the best map of the column. The annotator-derived posterior, isotonic regression of $c/3$ on $q$ fitted on the predictions and annotations on each patch (oracle), bounds the margin IoU of a calibrated map of $q$. The hard Dice of $\{q > 0.5\}$, mean over cases, is taken against the annotators' majority $1\{c \ge 2\}$ on the cases with three annotations ($48$ with tumor in the scored region) and against the KiTS label on all held-out cases ($76$).}
  \label{tab:annot:training}
\end{table}

%% file: appendix_sec/31_conditioning.tex
\FloatBarrier
\section{Other conditioning schemes}
\label{sec:suppl:condvar}
$\Psi_{f,D}$ is parameterized by both $f$ and $D$, while the conditioned fitted maps of Sec.~\ref{sec:baselines} depend on $f$ alone. We therefore also condition isotonic regression and beta calibration on $D$ alone and on $(f, D)$ jointly, with the $D$ that is estimated together with $f$ (Eqs.~\eqref{eq:fdfixed} and~\eqref{eq:feff}). For $D$, every training voxel is weighted by $\exp\!\bigl(-(\log D_k - \log D)^2/2h^2\bigr)$. For $(f, D)$, by the product of this weight and the weight in $\log f$ of Sec.~\ref{sec:baselines}. The bandwidth is $h = 1$ in both coordinates. All maps are fitted and evaluated as in Table~\ref{tab:heldout} (Table~\ref{tab:condvar}) and Table~\ref{tab:operating:main}
(Table~\ref{tab:condvar:margin}).

Across the scored patches of a model, $f$ varies far more than $D$: the middle $80\%$ of the patches span a
factor of $2.7$ to $76$ in $f$ and of at most $1.7$ in $D$, except KiTS \texttt{3d\_lowres} ($5.3$).
Conditioning on $D$ alone stays close to one map per model in ECE and NLL, and conditioning on $(f, D)$ close
to $f$ alone. In the margins, adding $D$ to $f$ raises the IoU on some lesion models, while $\Psi$ remains
the best map on the same three of the six models as in Table~\ref{tab:operating:main}.

\input{tables/tab_condvar}
\input{tables/tab_condvar_margin}

%% file: tables/tab_condvar.tex
\begin{table}[!ht]
  \centering\small
  \setlength{\tabcolsep}{2pt}
  \resizebox{\textwidth}{!}{%
  \begin{tabular}{lcccccccccccccccccccc}
    \toprule
    & \multicolumn{2}{c}{Panc. l}
    & \multicolumn{2}{c}{Panc. f}
    & \multicolumn{2}{c}{Spleen l}
    & \multicolumn{2}{c}{Spleen f}
    & \multicolumn{2}{c}{KiTS l}
    & \multicolumn{2}{c}{KiTS f}
    & \multicolumn{2}{c}{Colon l}
    & \multicolumn{2}{c}{Colon f}
    & \multicolumn{2}{c}{Liver l}
    & \multicolumn{2}{c}{Liver f} \\
    \cmidrule(lr){2-3}\cmidrule(lr){4-5}\cmidrule(lr){6-7}\cmidrule(lr){8-9}\cmidrule(lr){10-11}\cmidrule(lr){12-13}\cmidrule(lr){14-15}\cmidrule(lr){16-17}\cmidrule(lr){18-19}\cmidrule(lr){20-21}
    method & ECE & NLL & ECE & NLL & ECE & NLL & ECE & NLL & ECE & NLL & ECE & NLL & ECE & NLL & ECE & NLL & ECE & NLL & ECE & NLL \\
    \midrule
    \multicolumn{21}{l}{\emph{beta}\;\footnotesize(bold: best in this block)} \\
    beta & \textbf{.055} & \textbf{.356} & .059 & .418 & \textbf{.011} & .113 & .046 & .195 & .035 & .301 & .083 & .464 & .042 & .431 & .111 & .486 & .074 & .445 & \textbf{.124} & \textbf{.585} \\
    beta$_{f}$ & \textbf{.055} & \textbf{.356} & \textbf{.055} & \textbf{.416} & .012 & \textbf{.112} & \textbf{.043} & \textbf{.191} & \textbf{.028} & .273 & .058 & \textbf{.419} & \textbf{.033} & \textbf{.429} & \textbf{.085} & .476 & \textbf{.073} & \textbf{.379} & .140 & .617 \\
    beta$_{D}$ & \textbf{.055} & \textbf{.356} & .059 & .418 & \textbf{.011} & .113 & .046 & .195 & .032 & .291 & .086 & .465 & .040 & .431 & .110 & .485 & .075 & .445 & \textbf{.124} & \textbf{.585} \\
    beta$_{f,D}$ & \textbf{.055} & \textbf{.356} & \textbf{.055} & \textbf{.416} & .012 & \textbf{.112} & \textbf{.043} & \textbf{.191} & .029 & \textbf{.268} & \textbf{.057} & .425 & \textbf{.033} & \textbf{.429} & \textbf{.085} & \textbf{.475} & \textbf{.073} & \textbf{.379} & .139 & .614 \\
    \addlinespace
    \multicolumn{21}{l}{\emph{isotonic}\;\footnotesize(bold: best in this block)} \\
    isotonic & \textbf{.026} & \textbf{.334} & .030 & .400 & \textbf{.005} & .106 & \textbf{.037} & .184 & .032 & .299 & .069 & .460 & .054 & .427 & .108 & .542 & \textbf{.063} & .450 & .130 & .664 \\
    isotonic$_{f}$ & .027 & \textbf{.334} & \textbf{.028} & \textbf{.397} & .006 & \textbf{.105} & .041 & .183 & .015 & .263 & \textbf{.044} & \textbf{.405} & .047 & \textbf{.422} & \textbf{.084} & \textbf{.532} & .071 & \textbf{.432} & .123 & .666 \\
    isotonic$_{D}$ & \textbf{.026} & \textbf{.334} & .031 & .400 & \textbf{.005} & .106 & .038 & .184 & .029 & .290 & .073 & .460 & .055 & .427 & .108 & .542 & \textbf{.063} & .450 & .130 & .663 \\
    isotonic$_{f,D}$ & .027 & \textbf{.334} & \textbf{.028} & \textbf{.397} & .006 & \textbf{.105} & .041 & \textbf{.182} & \textbf{.010} & \textbf{.256} & .048 & .409 & \textbf{.046} & .423 & .085 & \textbf{.532} & .071 & \textbf{.432} & \textbf{.121} & \textbf{.662} \\
    \bottomrule
  \end{tabular}%
  }
  \caption{\textbf{Conditioning the fitted maps on $f$, $D$ or $(f, D)$.} ECE and NLL as in Table~\ref{tab:heldout}, every map fitted leave one case out on the held-out labels. The rows without subscript and with subscript $f$ are those of Table~\ref{tab:heldout}.}
  \label{tab:condvar}
\end{table}

%% file: tables/tab_condvar_margin.tex
\begin{table}[!ht]
  \centering\small
  \setlength{\tabcolsep}{3pt}
  \resizebox{\textwidth}{!}{%
  \begin{tabular}{lrccccccccc}
    \toprule
    & & \multicolumn{4}{c}{beta} & \multicolumn{4}{c}{isotonic} & \\
    \cmidrule(lr){3-6}\cmidrule(lr){7-10}
    model & $n$ & beta & beta$_{f}$ & beta$_{D}$ & beta$_{f,D}$ & isotonic & isotonic$_{f}$ & isotonic$_{D}$ & isotonic$_{f,D}$ & $\Psi(f_{\mathrm{eff}}, D_{\mathrm{eff}})$ \\
    \midrule
    KiTS l     & 141 & $.26_{\pm .03}$ & $.35_{\pm .04}^\ast$ & $.31_{\pm .04}^\ast$ & $.36_{\pm .04}^\ast$ & $.30_{\pm .03}$ & $.34_{\pm .03}$ & $.36_{\pm .04}^\ast$ & $.39_{\pm .04}^\ast$ & $\mathbf{.42}_{\pm .04}$ \\
    KiTS f     & 133 & $.28_{\pm .03}$ & $.34_{\pm .03}^\ast$ & $.32_{\pm .03}$ & $.34_{\pm .03}^\ast$ & $.28_{\pm .03}$ & $\mathbf{.40}_{\pm .03}^\ast$ & $.35_{\pm .03}^\ast$ & $.39_{\pm .03}^\ast$ & $.34_{\pm .03}$ \\
    Colon l    &  35 & $.32_{\pm .06}$ & $.36_{\pm .07}$ & $.35_{\pm .07}^\ast$ & $.36_{\pm .07}$ & $.38_{\pm .07}$ & $.39_{\pm .07}$ & $.41_{\pm .07}$ & $.39_{\pm .07}$ & $\mathbf{.43}_{\pm .08}$ \\
    Colon f    &  17 & $.26_{\pm .08}$ & $.46_{\pm .10}^\ast$ & $.38_{\pm .08}^\ast$ & $.46_{\pm .10}^\ast$ & $.27_{\pm .09}$ & $\mathbf{.48}_{\pm .08}^\ast$ & $.39_{\pm .08}$ & $\mathbf{.48}_{\pm .08}^\ast$ & $.45_{\pm .11}$ \\
    Liver l    &  34 & $.38_{\pm .11}$ & $.37_{\pm .09}$ & $.37_{\pm .11}$ & $.37_{\pm .09}$ & $.43_{\pm .11}$ & $.48_{\pm .11}^\ast$ & $.43_{\pm .11}$ & $\mathbf{.49}_{\pm .11}^\ast$ & $.47_{\pm .10}$ \\
    Liver f    &  57 & $.22_{\pm .04}$ & $.36_{\pm .05}^\ast$ & $.30_{\pm .05}^\ast$ & $.39_{\pm .05}^\ast$ & $.27_{\pm .04}$ & $.40_{\pm .05}^\ast$ & $.34_{\pm .06}^\ast$ & $.44_{\pm .06}^\ast$ & $\mathbf{.47}_{\pm .06}$ \\
    \bottomrule
  \end{tabular}%
  }
  \caption{\textbf{Uncertainty margins of the fitted maps conditioned on $f$, $D$ or $(f, D)$.} The score, population and $\Psi$ of Table~\ref{tab:operating:main}, every fitted map fitted leave one case out on the held-out labels. $^\ast$ marks a conditioned map significantly above the same family with one map per model; \textbf{bold} highlights the best map of the row.}
  \label{tab:condvar:margin}
\end{table}